%% file: main.tex
\documentclass[10pt,twocolumn,letterpaper]{article}

\usepackage[review]{cvpr}
\makeatletter
\ClearShipoutPicture             
\toggletrue{cvprfinal}           
\makeatother
\def\confName{}\def\confYear{}
\makeatletter
\def\@maketitle{%
   \newpage
   \null
   \vskip \titletopskip
   \begin{center}
      {\Large \bf \@title \par}
      \vspace*{\titleauthorskip}{%
        \large
        \lineskip .5em
        \begin{tabular}[t]{c}\@author\end{tabular}
        \par
      }
      \vspace*{\authorbottomskip}
   \end{center}
}

\makeatother
\newcommand{\titletopskip}{0.375in}
\newcommand{\titleauthorskip}{14pt}
\newcommand{\authorbottomskip}{6pt}

\input{preamble}

\definecolor{cvprblue}{rgb}{0.21,0.49,0.74}
\usepackage{capt-of}
\usepackage{placeins}
\usepackage{listings}
\usepackage[pagebackref,breaklinks,colorlinks,allcolors=cvprblue]{hyperref}

\title{ViewFly: Semantic Viewpoint Goal Planning for\\Zero-Shot Aerial Vision-and-Language Navigation}

\author{Luxia Ai, Haopeng Chen, and Wenbing Tao}

\begin{document}
\twocolumn[{%
\renewcommand\twocolumn[1][]{#1}%
\maketitle
\begin{center}
  \centering
  \includegraphics[width=\textwidth]{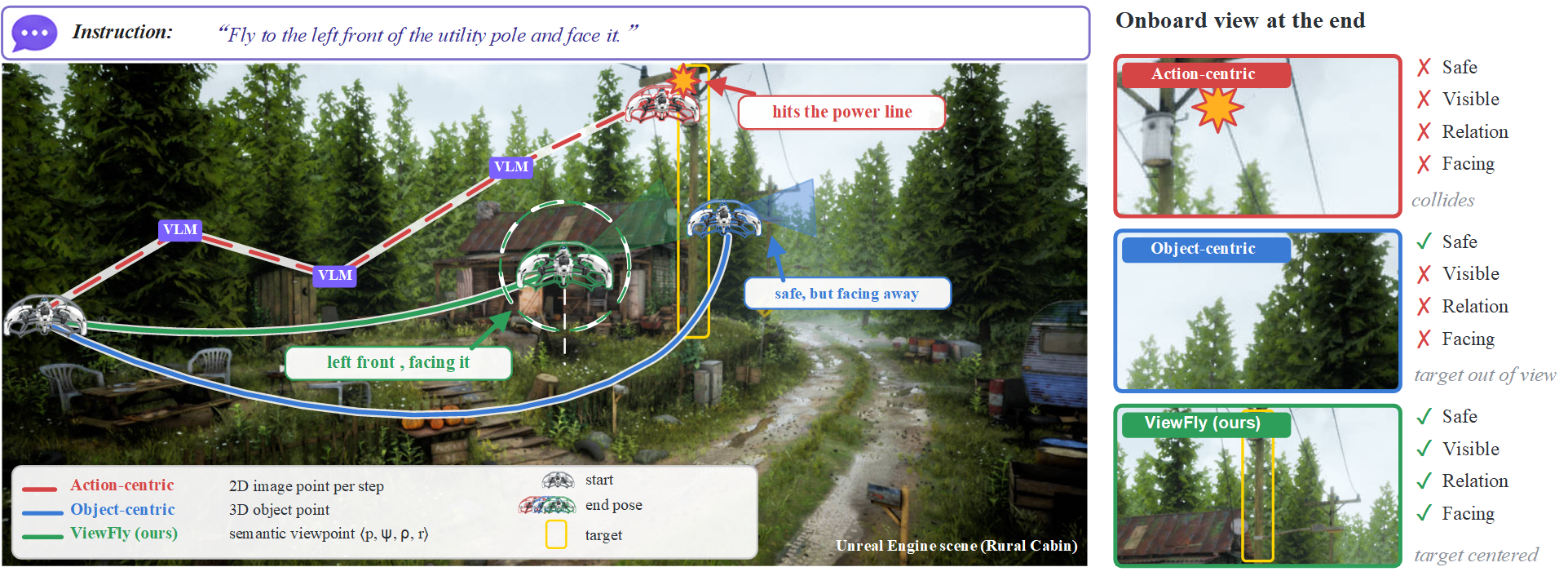}
  \vspace{-1.2em}
  \captionof{figure}{\textbf{Reaching the target is not the same as observing it.}
  The instruction is ``Fly to the left front of the utility pole and face it'' in an Unreal Engine scene.
  All UAVs start from the same pose.
  An action-centric method asks the VLM for a 2D image point at every step, and it hits the power line.
  An object-centric method flies to the 3D point of the pole.
  It stays safe, but it ends facing away, and the pole leaves the view.
  \ours flies to a semantic viewpoint.
  It stops at the left front of the pole and faces it.
  Right, the onboard view at the end of each episode, checked for safety, visibility, relation, and facing.}
  \label{fig:teaser}
\end{center}
\vspace{-0.4em}
}]
{\renewcommand{\thefootnote}{}\scriptsize%
\footnotetext{*This work was not supported by any organization.}%
\footnotetext{The authors are with the State Key Laboratory of Multispectral Information Intelligent Processing Technology, School of Artificial Intelligence and Automation, Huazhong University of Science and Technology, Wuhan 430074, China (e-mail: luxiaai@hust.edu.cn; m202473877@hust.edu.cn; wenbingtao@hust.edu.cn).}}
\input{sec/0_abstract}
\input{sec/1_intro}
\input{sec/2_related}
\input{sec/3_method}
\input{sec/4_experiments}
\input{sec/5_conclusion}
\clearpage
\makeatletter
\setlength{\@fptop}{0pt}\setlength{\@fpsep}{14pt}\setlength{\@dblfptop}{0pt}\setlength{\@dblfpsep}{14pt}
\makeatother
\renewcommand{\dblfloatpagefraction}{0.85}\renewcommand{\floatpagefraction}{0.85}
\renewcommand{\dbltopfraction}{0.95}\renewcommand{\topfraction}{0.9}\renewcommand{\textfraction}{0.07}
\setcounter{dbltopnumber}{2}\setcounter{topnumber}{3}\setcounter{totalnumber}{5}
\setcounter{section}{0}
\setcounter{figure}{0}
\setcounter{table}{0}
\setcounter{equation}{0}
\renewcommand{\thetable}{S\arabic{table}}
\renewcommand{\thefigure}{S\arabic{figure}}
\renewcommand{\thesection}{S\arabic{section}}
\renewcommand{\theequation}{S\arabic{equation}}
\renewcommand{\theHtable}{S\arabic{table}}
\renewcommand{\theHfigure}{S\arabic{figure}}
\renewcommand{\theHsection}{S\arabic{section}}
\renewcommand{\theHequation}{S\arabic{equation}}
\maketitlesupplementary
\input{sec/X_suppl}

\FloatBarrier
\section*{LLM Usage Statement}
We used Anthropic Claude to assist with drafting, language polishing, editing, Chinese--English translation, \LaTeX{} layout and formatting checks, plotting scripts for data figures, and bibliographic verification of author-prepared materials.
All technical designs, implementations, experimental settings, numerical results, and scientific claims were conceived, executed, and verified by the authors, who take full responsibility for the contents of this paper.

{
    \small
    \bibliographystyle{ieeenat_fullname}
    \bibliography{main}
}

\end{document}

%% file: preamble.tex
\renewcommand{\paragraph}[1]{\par\vspace{0.35em}\noindent\textbf{#1}\ }

\usepackage{booktabs}
\usepackage{multirow}
\usepackage{amsmath,amssymb}
\usepackage{bm}
\usepackage{pifont}
\usepackage{xspace}
\usepackage{makecell}
\newcommand{\cmark}{\ding{51}}
\newcommand{\xmark}{\ding{55}}
\newcommand{\ours}{ViewFly\xspace}
\newcommand{\bench}{ViewBench\xspace}

\DeclareMathOperator*{\argmax}{arg\,max}
\definecolor{phgray}{gray}{0.55}

\renewcommand{\topfraction}{0.92}

\renewcommand{\textfraction}{0.08}
\renewcommand{\floatpagefraction}{0.85}
\renewcommand{\dbltopfraction}{0.92}
\renewcommand{\dblfloatpagefraction}{0.85}
\usepackage{algorithm}
\usepackage[noend]{algpseudocode}
\algrenewcommand\algorithmiccomment[1]{\hfill{\color{gray}$\triangleright$ #1}}
\usepackage{colortbl}
\definecolor{bestc}{RGB}{120,200,135}
\definecolor{secondc}{RGB}{208,239,212}
\newcommand{\best}[1]{\cellcolor{bestc}#1}
\newcommand{\second}[1]{\cellcolor{secondc}#1}

%% file: sec/0_abstract.tex
\begin{abstract}
Zero-shot aerial vision-and-language navigation (AVLN) asks a UAV to follow free-form instructions in unseen scenes.
Recent methods use vision-language models (VLMs) to locate the target, then fly toward it.
However, reaching the target is not the same as observing it.
The UAV may stop too close or face away.
It may also ignore relations such as ``the left front of the pole''.
We argue that the planning goal should be a viewpoint, not an object position.
We present \ours, a zero-shot AVLN framework built on \emph{semantic viewpoint goals}.
A semantic viewpoint goal holds a viewing position, a terminal yaw, a viewing distance, and a language relation.
When the target is visible, \ours samples relation-conditioned viewpoints and scores them by geometry.
When the target is not visible, the same representation produces search viewpoints.
A viewpoint lifecycle locks the target and calls the VLM only on events, about 6 times per episode.
A light planner then flies to the viewpoint and aligns the yaw in one forward pass.
The planner is trained only with privileged simulation costs.
It needs no language data, no expert trajectories, and no manual labels.
We also build \bench, a relation-centric benchmark with viewpoint-aware metrics.
Experiments on \bench, UAV-ON, and AerialVLN-S show that \ours achieves the best success rate on all three benchmarks.
\end{abstract}

%% file: sec/1_intro.tex
\section{Introduction}
\label{sec:intro}

UAVs are moving from expert remote control to natural language interaction.
A user may say ``check the left side of the white truck'' or ``hover above the fountain''.
This setting is called aerial vision-and-language navigation (AVLN)~\cite{liu2023aerialvln,lee2025citynav,wang2025openuav,gao2026openfly}.
Most AVLN methods learn a policy from expert demonstrations, which needs large datasets and many GPUs, and they generalize poorly to unseen scenes and new instruction styles~\cite{hu2025spf,xu2026fly0}.

Zero-shot AVLN offers another route, and it reuses a pretrained vision-language model (VLM) without task-specific training.
SPF~\cite{hu2025spf} asks the VLM to mark a 2D waypoint on the image at each step.
We call this design action-centric, since the VLM output is the next action.
It calls the VLM at every step, and its waypoints are not checked against depth.
On the benchmark of OnFly~\cite{zheng2026onfly}, SPF reaches 26.4\% success with a 42.7\% collision rate.
Fly0~\cite{xu2026fly0} and OnFly~\cite{zheng2026onfly} ground the target, lift it to 3D, and hand it to a geometric planner.
We call this design object-centric, since the goal is the object position.
Safety improves greatly, and OnFly reports 67.8\% success on its own benchmark.
Yet the UAV may end next to the object surface, or arrive safely while the camera faces away.
The goal also cannot express ``the left front of the pole'' or ``above the sign''.
We call this the observation gap: the UAV reaches the target, but it does not observe it well.
\Cref{fig:teaser} checks the end pose for safety, visibility, relation, and facing.
The action-centric UAV fails all four checks, and the object-centric UAV passes only the safety check.
Evidence from other fields shows that this gap matters.
MSGNav~\cite{huang2026msgnav} names it the ``last-mile'' problem of ground navigation.
Only adding a visible-viewpoint decision raises its success from 33.91\% to 51.97\%.
SoraNav~\cite{song2026soranav} counts a success only when the goal is visible at arrival.
SINGER~\cite{adang2026singer} keeps the query in view more often, and its arrival rate rises as well.
None of them handles 3D aerial viewpoints, language relations, and yaw alignment together.
Local planners add another gap.
Ego-Planner~\cite{zhou2021egoplanner}, Fast-Planner~\cite{zhou2019fastplanner}, and YOPO~\cite{lu2024yopo} accept a position goal, and terminal yaw and target visibility are not part of their optimization.

We present \ours.
Existing zero-shot methods tell the UAV where the target is.
\ours tells the UAV where to observe it from, which way to face, and how far to stay.
We call this goal a semantic viewpoint goal (SVG), $g=\langle\mathbf{p},\psi,\rho,r\rangle$ (\cref{fig:overview}).
An SVG is directly executable by a local planner, and it keeps the language relation.
\ours builds target viewpoints for visible targets and search viewpoints for invisible ones.
A viewpoint lifecycle locks the target and calls the VLM only on semantic events, so the VLM leaves the control loop.
A privileged viewpoint planner outputs a collision-free trajectory with terminal yaw in one pass.
It is trained only with privileged simulation costs, and the full training fits on two RTX 3090 Ti GPUs.
Our contributions are as follows.
\begin{itemize}
  \item \textbf{A new goal representation.}
  The semantic viewpoint goal unifies viewing position, terminal yaw, viewing distance, and language relation, and shifts the goal of zero-shot AVLN from ``where the object is'' to ``where to observe it''.
  \item \textbf{Unified viewpoint generation.}
  Relation-conditioned target viewpoints and search viewpoints share one framework, and an event-triggered lifecycle cuts VLM calls to a few per episode.
  \item \textbf{A privileged viewpoint planner.}
  It outputs a collision-free trajectory with terminal yaw in one forward pass and is trained without language, expert trajectories, or manual labels.
  \item \textbf{Observation-centric evaluation.}
  We build \bench, a relation-centric test set with labeled viewpoint regions (\cref{fig:bench}), and evaluate on \bench, UAV-ON~\cite{xiao2025uavon}, and AerialVLN-S~\cite{liu2023aerialvln}.
\end{itemize}

%% file: sec/2_related.tex
\begin{figure*}[t]
  \centering
  \includegraphics[width=\textwidth]{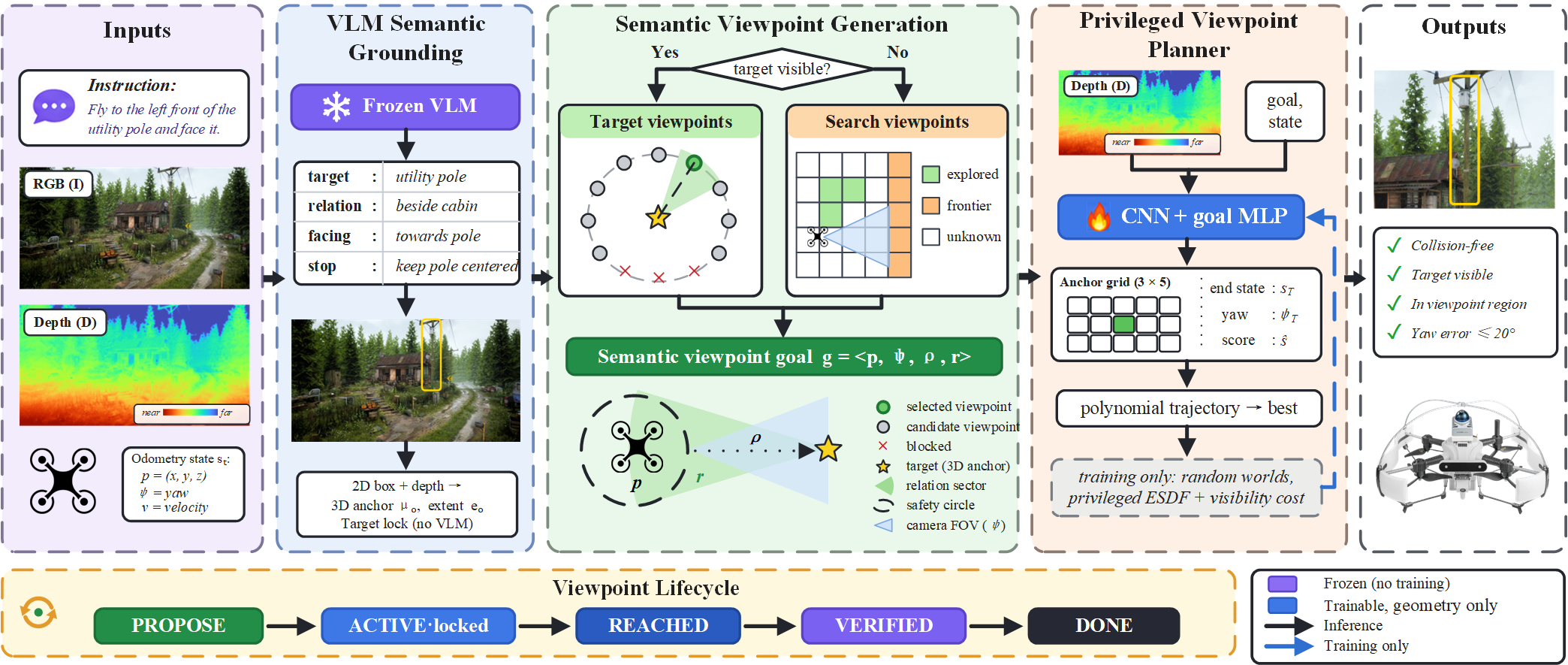}
  \vspace{-1.5em}
  \caption{\textbf{Overview of \ours.}
  The inputs are the instruction, RGB, depth, and the odometry state $\mathbf{s}_t$.
  A frozen VLM parses the instruction once and grounds the target.
  Depth back-projection turns the 2D box into a 3D anchor, which is then locked without the VLM.
  If the target is visible, \ours scores target viewpoints around the anchor.
  Otherwise, it scores search viewpoints at frontiers.
  Both give one semantic viewpoint goal $g=\langle\mathbf{p},\psi,\rho,r\rangle$.
  The privileged viewpoint planner turns $g$ into a collision-free trajectory with terminal yaw.
  Only the planner is trained, and only with privileged simulation costs.
  The viewpoint lifecycle calls the VLM only on events.
  The four outputs on the right are the checks of the viewpoint success rate.}
  \label{fig:overview}
\end{figure*}

\section{Related Work}
\label{sec:related}

\paragraph{Aerial vision-and-language navigation.}
Vision-and-language navigation was first posed on indoor navigation graphs~\cite{anderson2018vln} and later moved to continuous environments~\cite{krantz2020vlnce}.
AerialVLN~\cite{liu2023aerialvln} brought the task to city-scale UAV flight with crowd-sourced instructions.
AVDN~\cite{fan2023avdn} studied dialog-based aerial navigation on satellite images.
CityNav~\cite{lee2025citynav} used real point clouds and goal descriptions.
OpenUAV~\cite{wang2025openuav} added realistic 6-DoF flight and assistant guidance.
OpenFly~\cite{gao2026openfly} scaled data with automatic instruction generation.
UAV-Flow~\cite{wang2025uavflow} focused on short-range fine-grained commands.
UAV-ON~\cite{xiao2025uavon} defined aerial object-goal navigation with instance-level descriptions.
Most methods on these benchmarks train end-to-end policies, add grid or map memories~\cite{zhao2025gridmm,jiang2025longfly}, coordinate several agents~\cite{wu2025aeroduo}, or fine-tune a VLM on aerial trajectories~\cite{cai2025flightgpt,sun2026autofly}.
They need large amounts of data and compute, and they transfer poorly to new scenes~\cite{liu2023aerialvln,wang2025openuav,gao2026openfly}.
None of these benchmarks checks how the target is observed at the stop.

\paragraph{Zero-shot aerial vision-and-language navigation.}
Early work prompted language models to choose discrete skills~\cite{chen2023typefly}.
PIVOT~\cite{nasiriany2024pivot} overlays candidate points and lets a VLM pick one.
SPF~\cite{hu2025spf} reframes action prediction as 2D waypoint grounding.
CityNavAgent~\cite{zhang2025citynavagent} and STMR~\cite{gao2024stmr} build semantic maps for long routes.
LookasideVLN~\cite{ning2026lookaside} uses direction cues to disambiguate landmarks.
Fly0~\cite{xu2026fly0} decouples semantic grounding from geometric planning.
OnFly~\cite{zheng2026onfly} adds dual agents, hybrid memory, and verified local planning.
USS-Nav~\cite{gai2026ussnav} builds a light spatio-semantic scene graph for UAV object search.
Their final goal is still an image point, an object point, or a heading, whereas \ours keeps the decoupled design and changes the goal itself.

\paragraph{Viewpoint \& Planner.}
In embodied navigation, VLFM~\cite{yokoyama2024vlfm} and UniGoal~\cite{yin2025unigoal} use value maps or graphs to choose frontiers.
MSGNav~\cite{huang2026msgnav} shows that a visible final viewpoint fixes many ground navigation failures.
SoraNav~\cite{song2026soranav} counts a success only when the goal is visible.
SINGER~\cite{adang2026singer} keeps semantic queries in view during flight.
In robotics, next-best-view planners~\cite{bircher2016nbv} and frontier explorers such as FUEL~\cite{zhou2021fuel} score viewpoints by information gain, but they observe the whole scene rather than one named target.
We extend this idea to 3D aerial viewpoints with relations and yaw.
For local planning, Fast-Planner~\cite{zhou2019fastplanner} and Ego-Planner~\cite{zhou2021egoplanner} optimize position trajectories.
Both rely on a Euclidean signed distance field built online~\cite{oleynikova2017voxblox}.
Learned planners train a sensorimotor policy with a privileged expert~\cite{chen2019cheating,loquercio2021learning}, and YOPO~\cite{lu2024yopo} outputs trajectories in one pass using privileged map costs.
These planners treat the goal as a point, while our planner takes a full viewpoint goal and learns terminal yaw and visibility from privileged costs.

%% file: sec/3_method.tex
\section{Method}
\label{sec:method}

\subsection{Problem Formulation and Overview}
\label{sec:problem}

At time $t$, the UAV receives an RGB image $I_t$, a depth image $D_t$, and an odometry state $\mathbf{s}_t$, which holds the position $\mathbf{p}_t$, the yaw $\psi_t$, and the velocity $\mathbf{v}_t$.
A natural language instruction $L$ is given at the start, and the UAV must stop at a state that satisfies it.
We do not train on any AVLN data, and the VLM stays frozen.
Prior zero-shot methods hand the planner a 2D image point~\cite{hu2025spf} or a 3D object point $\mathbf{p}_o$~\cite{xu2026fly0,zheng2026onfly}, neither of which says how the target should be observed.
We require a stricter end state: the UAV stops without collision, sees the target, satisfies the relation, and faces the target, which are the four outputs in \cref{fig:overview}.
\ours reaches this state with five parts.
A frozen VLM parses $L$ into subgoals and grounds each target as a 3D anchor.
Viewpoint generation turns the anchor, or a search cue, into a semantic viewpoint goal $g$.
A viewpoint lifecycle decides when $g$ changes and when the VLM is called.
A privileged viewpoint planner (PVP), the only trained part, maps $(D_t, g, \mathbf{s}_t)$ to a trajectory.

\subsection{Semantic Viewpoint Goal}
\label{sec:svg}

A semantic viewpoint goal (SVG) is
\begin{equation}
  g = \langle \mathbf{p}, \psi, \rho, r \rangle, \qquad \mathbf{m} = (\delta, \kappa, c).
  \label{eq:svg}
\end{equation}
Here $\mathbf{p}\in\mathbb{R}^3$ is the viewing position, and $\psi$ is the desired yaw at arrival.
$\rho$ is the viewing distance from $\mathbf{p}$ to the target anchor.
$r$ is the language relation, such as \texttt{front}, \texttt{left-front}, or \texttt{above}.
The meta fields $\mathbf{m}$ hold the safety radius $\delta$, the goal type $\kappa\in\{\textsc{tgt},\textsc{srch}\}$, and the confidence $c\in[0,1]$.
Yaw tells the planner where to look, the viewing distance keeps the whole target in view, the safety radius keeps the stop away from obstacles, and the relation keeps the language meaning, while the type and the confidence decide when to switch goals or call the VLM again.
An object-point goal is a special case with $\mathbf{p}=\mathbf{p}_o$, no yaw, $\rho=0$, and no relation.

\subsection{VLM-based Semantic Grounding}
\label{sec:grounding}

The VLM is the only semantic module in \ours, and every query returns strict JSON so that its output can be checked.
When $L$ arrives, the VLM parses it once into an ordered list of subgoals $q_k=(o_k, r_k, f_k, \sigma_k)$.
They are the target phrase, the relation, the facing requirement, and the stop condition; for the instruction in \cref{fig:overview}, $o_k$ is ``utility pole'', $f_k$ is ``towards pole'', and $\sigma_k$ is ``keep pole centered''.
For subgoal $q_k$, the VLM then inspects $I_t$ and, if the target is visible, returns a 2D box $\mathbf{b}$, a grounding score $c_g$, and whether the object has an intrinsic front, such as a door.
Otherwise, it returns a coarse search cue, such as ``behind the building on the right''.

Given $\mathbf{b}$, we keep the dominant depth cluster $\mathcal{B}$ inside the box and back-project it to the world frame,
\begin{equation}
  \mathcal{P}_o = \big\{\, \mathbf{T}_{wc}\big(D_t(\mathbf{u})\, \mathbf{K}^{-1}\tilde{\mathbf{u}}\big) \;\big|\; \mathbf{u}\in\mathcal{B} \,\big\},
  \label{eq:lift}
\end{equation}
where $\mathbf{K}$ is the camera intrinsic matrix, $\mathbf{T}_{wc}$ comes from $\mathbf{s}_t$, and $\tilde{\mathbf{u}}$ is the homogeneous pixel.
The 3D anchor $\bm{\mu}_o$ and the extent $\mathbf{e}_o$ are the median and the range of $\mathcal{P}_o$.
Unlike Fly0~\cite{xu2026fly0}, we keep the whole point set, since visibility and safety need it.
The anchor is then locked in the world frame: at each step, we reproject it into the current view, and depth-consistent points $\hat{\bm{\mu}}_t$ refine it, while its confidence decays whenever it is unseen,
\begin{equation}
  \bm{\mu}_o \leftarrow (1-\gamma)\,\bm{\mu}_o + \gamma\,\hat{\bm{\mu}}_t, \quad
  c_t = c_{t-1}\, e^{-\zeta \Delta t\,(1-\chi_t)},
  \label{eq:lock}
\end{equation}
where $\chi_t\in\{0,1\}$ indicates whether the anchor is observed, $\gamma$ is the refinement rate, and $\zeta$ is the decay rate.
No VLM call is needed during this target lock, so VLM latency leaves the control loop.
In short, the VLM decides what the target is and which relation is required, and geometry decides where exactly to observe it.

\subsection{Target Viewpoint Generation}
\label{sec:target_vp}

When the target is visible, we generate relation-conditioned viewpoints around the anchor.
We first define a local frame $\mathbf{R}_o$ at $\bm{\mu}_o$, whose forward axis points from the object to the UAV at grounding time.
This follows how people describe ``front'' from their own side, and an intrinsic front reported by the VLM replaces it.
Each relation $r$ maps to an azimuth $\alpha_r$ and an elevation $\beta_r$ in this frame.
For example, \texttt{left-front} is $(45^\circ, 15^\circ)$, and \texttt{above} is $(\cdot, 75^\circ)$.
We sample candidates on rings around the anchor,
\begin{equation}
\begin{aligned}
  \mathbf{p}_i &= \bm{\mu}_o + \rho_i\,\mathbf{R}_o
  \begin{bmatrix}\cos\beta_i\cos\alpha_i\\ \cos\beta_i\sin\alpha_i\\ \sin\beta_i\end{bmatrix}, \\
  \psi_i &= \operatorname{atan2}\big(\mu_{o,y}-p_{i,y},\ \mu_{o,x}-p_{i,x}\big),
\end{aligned}
  \label{eq:shell}
\end{equation}
where $\alpha_i$ covers all azimuths and $\beta_i\in\beta_r\pm\Delta\beta$.
The distance $\rho_i$ scales with the object size $\|\mathbf{e}_o\|$ and is clipped to $[\rho_{\min}, \rho_{\max}]$.
Each candidate faces the anchor, and candidates with $\mathrm{ESDF}(\mathbf{p}_i)<\delta$ are removed.

We score the remaining candidates by visibility, relation fit, clearance, and path cost.
Visibility is the ratio of object points seen from $\mathbf{p}_i$,
\begin{equation}
  V_i = \frac{1}{|\mathcal{P}_o|}\sum_{\mathbf{q}\in\mathcal{P}_o}
  \mathbb{I}\big[\mathbf{q}\in\mathcal{F}(\mathbf{p}_i,\psi_i)\big]\,
  \mathbb{I}\big[\mathrm{free}(\mathbf{p}_i\!\rightarrow\!\mathbf{q})\big],
  \label{eq:vis}
\end{equation}
where $\mathcal{F}$ is the camera frustum, and $\mathrm{free}$ casts a ray in the occupancy map.
Relation fit measures the angular gap to the relation sector,
\begin{equation}
  R_i = \exp\!\Big(-\frac{(\Delta\alpha_i)^2}{2\omega_\alpha^2}-\frac{(\beta_i-\beta_r)^2}{2\omega_\beta^2}\Big),
  \label{eq:rel}
\end{equation}
where $\Delta\alpha_i\in(-\pi,\pi]$ is the azimuth difference $\alpha_i-\alpha_r$ wrapped to one turn, and $\omega_\alpha, \omega_\beta$ set the width of the sector.
Clearance is $\Sigma_i=\min(1, \mathrm{ESDF}(\mathbf{p}_i)/\delta)$, and $C_i$ is the normalized path cost from the current position.
Each candidate is scored by
\begin{equation}
  S_i = w_v V_i + w_r R_i + w_s \Sigma_i - w_c C_i ,
  \label{eq:score}
\end{equation}
the best candidate $i^\star=\argmax_i S_i$ is selected, and its confidence is $c = c_g \cdot \tilde{S}_{i^\star}$, where $\tilde{S}$ is the normalized score.

\begin{figure*}[t]
  \centering
  \includegraphics[width=\textwidth]{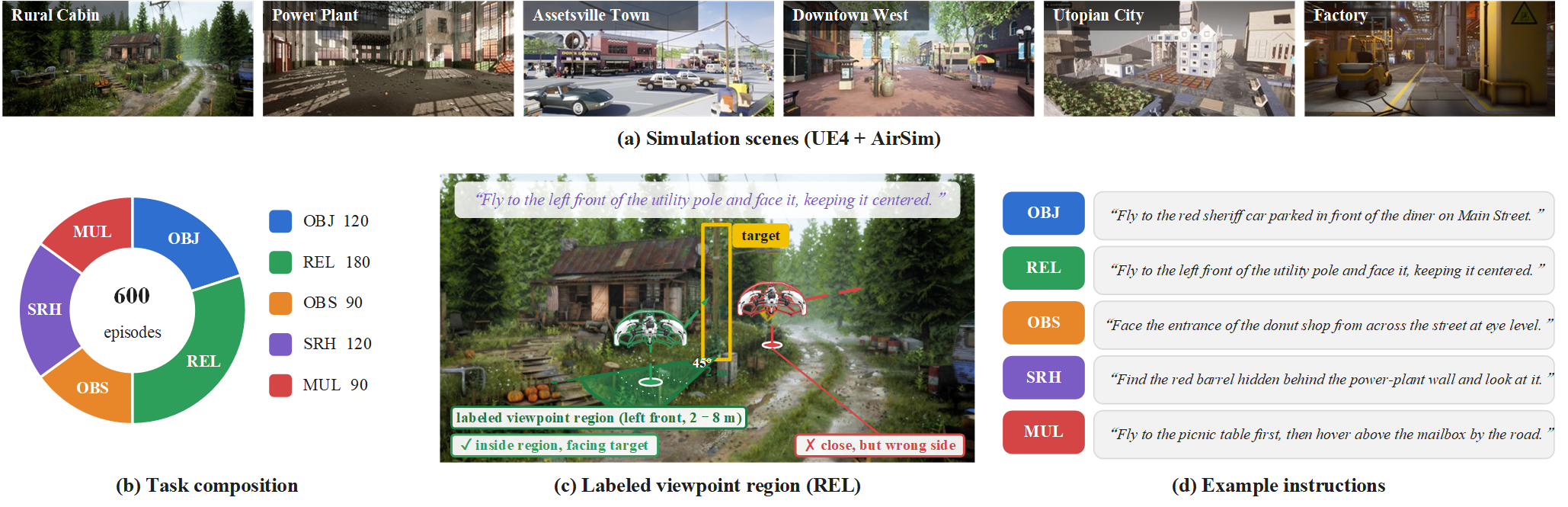}
  \vspace{-1.4em}
  \caption{\textbf{Overview of \bench.}
  (a) Six Unreal Engine scenes in AirSim, including two indoor scenes.
  (b) Task composition over five categories (600 episodes).
  (c) Each REL episode labels a viewpoint region, here the left front of the pole between 2\,m and 8\,m.
  A stop inside the region and facing the target succeeds.
  A close stop on the wrong side fails.
  (d) One example instruction per category.}
  \label{fig:bench}
\end{figure*}

\subsection{Search Viewpoint Generation}
\label{sec:search_vp}

When the target is not visible, we keep a coarse grid of explored, frontier, and unknown cells.
The VLM cue is converted into a heading sector $\Theta_c$, and the candidates are frontier cells inside $\Theta_c$.
Higher candidates are added because altitude often reveals hidden targets, and each search candidate is scored by
\begin{equation}
  S^{s}_j = w_g G_j + w_h H_j + w_s \Sigma_j - w_c C_j ,
  \label{eq:search}
\end{equation}
where $G_j$ is the normalized number of unknown cells in the camera FOV, and $H_j$ is the cosine between the candidate heading and the cue direction.
The best candidate becomes an SVG with $\kappa=\textsc{srch}$, and its yaw points to the center of the unknown region.
Since target and search goals share one representation, the planner and the lifecycle need no special case.

\subsection{Viewpoint Lifecycle}
\label{sec:lifecycle}

\begin{algorithm}[t]
\caption{Viewpoint lifecycle of one instruction}
\label{alg:lifecycle}
\small
\begin{algorithmic}[1]
\Require instruction $L$, stream $(I_t, D_t, \mathbf{s}_t)$
\State $\{q_k\} \gets \textsc{Parse}(L)$ \Comment{VLM}
\For{each subgoal $q_k$}
  \State $(\mathbf{b}, \text{cue}) \gets \textsc{Ground}(I_t, q_k)$ \Comment{VLM}
  \Repeat
    \State \textsc{Propose}: $g \gets$ target VP if $\mathbf{b}$, else search VP
    \Repeat \Comment{\textsc{Active}$\cdot$locked}
      \State execute $\textsc{PVP}(D_t, g, \mathbf{s}_t)$; update anchor by \cref{eq:lock}
      \State switch $g$ if $S_{\text{new}} > S_{\text{cur}} + \eta$
      \If{$c_t < c_{\min}$} re-ground \Comment{VLM}
      \EndIf
      \If{$g$ is search and target seen} \textbf{goto} \textsc{Propose}
      \EndIf
    \Until{$\|\mathbf{p}_t-\mathbf{p}\|<\epsilon_p$ and $|\psi_t-\psi|<\epsilon_\psi$} \Comment{\textsc{Reached}}
    \State $v \gets \textsc{Verify}(I_t, q_k)$ \Comment{VLM}
    \State update $r_k$ if $v=\textsc{adjust}$; re-ground if $v=\textsc{retry}$
  \Until{$v = \textsc{done}$} \Comment{\textsc{Verified}}
\EndFor
\State stop \Comment{\textsc{Done}}
\end{algorithmic}
\end{algorithm}

An SVG is not fixed once created, because the target may be occluded, mislocated, or found during search.
We manage each SVG with the five states at the bottom of \cref{fig:overview}, as listed in \cref{alg:lifecycle}.
A new goal is proposed after grounding and becomes \textsc{Active}$\cdot$locked once sent to the planner.
During flight, the anchor is refined without the VLM, and a new candidate replaces the goal only if it is better by a margin $\eta$, which prevents jitter.
The goal is \textsc{Reached} by a purely geometric check.
Only then does the VLM verify the view, and the goal becomes \textsc{Verified} and \textsc{Done}.
The VLM is thus called only at parsing, grounding, low confidence, and verification.
This also gives \ours an explicit stop signal, a known weakness of SPF-style methods~\cite{zheng2026onfly}.

\subsection{Privileged Viewpoint Planner}
\label{sec:planner}

Classical planners take a position goal, and terminal yaw and visibility are not part of their cost.
We therefore learn a light planner, PVP, that takes the full SVG.
Its inputs are a downsampled depth image $D_t$, the goal $g$, and the state $\mathbf{s}_t$, both expressed in the body frame.
A small CNN encodes depth, and a goal MLP encodes $(\mathbf{p}, \psi, \rho, \delta)$ and the state.
Following YOPO~\cite{lu2024yopo}, we place $M=3\times5$ anchored motion primitives in the camera frustum.
For each primitive $j$, the network predicts an end state $\mathbf{s}_{T,j}$, an end yaw $\psi_{T,j}$, and a score $\hat{s}_j$.
Position follows a quintic polynomial and yaw a cubic polynomial from the current state.
At test time, we execute the best-scored primitive in a receding horizon, and one forward pass takes a few milliseconds.

Training runs only in random simulated worlds with trees, poles, boxes, walls, and building blocks, where the full map is known.
Goals come from our own viewpoint generator around random objects, so the planner sees the same goal distribution as at test time.
For primitive $j$ with trajectory $\tau_j$, we compute
\begin{equation}
\begin{aligned}
  J(\tau_j) =\;& \lambda_{\text{col}} J_{\text{col}} + \lambda_{\text{sm}} J_{\text{smooth}} + \lambda_{\text{g}} J_{\text{goal}} \\
  &+ \lambda_{\psi} J_{\text{yaw}} + \lambda_{\text{vis}} J_{\text{vis}} + \lambda_{\text{dyn}} J_{\text{dyn}} .
\end{aligned}
\label{eq:cost}
\end{equation}
$J_{\text{col}}$ penalizes privileged ESDF values below $\delta$ along $\tau_j$, and $J_{\text{smooth}}$ penalizes jerk.
$J_{\text{goal}}$ penalizes the terminal distance to $\mathbf{p}$, and $J_{\text{yaw}}$ penalizes the wrapped terminal yaw error to $\psi$.
$J_{\text{vis}}$ uses the privileged visibility field and penalizes end states where the anchor is outside the view or occluded.
$J_{\text{dyn}}$ penalizes velocity and acceleration beyond the limits of the UAV.
All terms are differentiable with respect to the predicted end states, and the training loss is
\begin{equation}
  \mathcal{L} = \sum_{j=1}^{M} \Big( J(\tau_j) + \lambda_{\text{sc}}\,\big|\hat{s}_j - \mathrm{sg}[J(\tau_j)]\big| \Big),
  \label{eq:loss}
\end{equation}
where $\mathrm{sg}[\cdot]$ stops the gradient, so the score head learns to rank primitives by their cost.
No language, expert trajectory, or manual label is needed, and training takes about 14 hours on two RTX 3090 Ti GPUs.

%% file: sec/4_experiments.tex
\section{Experiments}
\label{sec:exp}

\begin{table*}[t]
\centering
\caption{\textbf{Main results on \bench.}
All methods use Qwen3-VL-8B and run under the same protocol.
$\dagger$ denotes our re-implementation from the paper.
The best and second-best results are highlighted in dark and light green.}
\label{tab:main}
\small
\setlength{\tabcolsep}{4.5pt}
\resizebox{\textwidth}{!}{%
\begin{tabular}{l l c c c c | c c c c | c}
\toprule
& & \multicolumn{4}{c|}{Standard metrics} & \multicolumn{4}{c|}{Observation metrics} & \\
Method & Goal type & SR$\uparrow$ & OSR$\uparrow$ & CR$\downarrow$ & FT(s)$\downarrow$ & VSR$\uparrow$ & TVR$\uparrow$ & RSR$\uparrow$ & YE($^\circ$)$\downarrow$ & VLM calls$\downarrow$ \\
\midrule
TypeFly~\cite{chen2023typefly} & skill & 5.0 & 16.8 & 63.5 & 36.1 & 1.2 & 20.3 & 8.4 & 78.6 & 9.8 \\
PIVOT~\cite{nasiriany2024pivot} & 2D point & 9.1 & 41.7 & 60.2 & 34.5 & 4.5 & 35.7 & 15.2 & 66.1 & 41.3 \\
SPF~\cite{hu2025spf} & 2D waypoint & 22.9 & 58.3 & 40.5 & 41.0 & 12.1 & 41.5 & 22.4 & 63.5 & 24.6 \\
SPF w/ planner & 2D waypoint & 39.6 & \second{77.4} & 5.3 & 51.6 & 19.8 & 49.6 & 27.9 & 57.2 & 26.1 \\
Fly0~\cite{xu2026fly0} & 3D point & 61.0 & 72.6 & 4.1 & 30.2 & 28.7 & 55.1 & 33.0 & 51.9 & \second{7.8} \\
OnFly$^\dagger$~\cite{zheng2026onfly} & 3D point & \second{64.8} & 76.0 & \second{3.0} & \second{28.3} & \second{31.4} & \second{58.2} & \second{35.7} & \second{48.3} & 52.0 \\
\midrule
\textbf{\ours (ours)} & SVG & \best{74.5} & \best{83.2} & \best{2.1} & \best{24.6} & \best{61.3} & \best{88.4} & \best{79.6} & \best{9.8} & \best{5.9} \\
\bottomrule
\end{tabular}%
}
\end{table*}

\subsection{Experimental Setup}
\label{sec:setup}

\paragraph{Benchmarks.}
We evaluate on three benchmarks.
(1) \bench, our relation-centric benchmark.
(2) UAV-ON~\cite{xiao2025uavon}, an aerial object-goal benchmark with instance-level descriptions.
(3) AerialVLN-S~\cite{liu2023aerialvln}, a route-following benchmark with long instructions.

\paragraph{\bench.}
Existing benchmarks only check the distance to the goal.
We therefore build \bench in Unreal Engine with AirSim~\cite{shah2018airsim} (\cref{fig:bench}).
It contains 600 episodes in six scenes, four outdoor and two indoor, and five categories.
\textbf{OBJ} asks the UAV to reach an object.
\textbf{REL} asks for a viewpoint under a relation, such as ``the left front of the pole''.
\textbf{OBS} asks to face a named part, such as the entrance of a shop.
\textbf{SRH} starts with the target out of view.
\textbf{MUL} chains two subgoals.
The five categories have 120, 180, 90, 120, and 90 episodes.
Following OnFly~\cite{zheng2026onfly}, a large VLM drafts instructions from goal-view images, and we check them by hand.
Each episode stores a target box and a ground-truth viewpoint region, not only a goal point.
For REL and OBS, the region is the $45^\circ$ relation sector between 2\,m and 8\,m from the target (\cref{fig:bench}c).
For OBJ and SRH, it is a ring with the same distances.

\begin{table}[t]
\centering
\caption{\textbf{Results on UAV-ON (overall split).} Trained and zero-shot baselines are copied from APEX~\cite{zhang2026apex}. SR uses a 20\,m radius.}
\label{tab:uavon}
\small
\setlength{\tabcolsep}{4pt}
\resizebox{\linewidth}{!}{%
\begin{tabular}{l c c c c c}
\toprule
Method & Zero-shot & SR$\uparrow$ & NE$\downarrow$ & OSR$\uparrow$ & SPL$\uparrow$ \\
\midrule
Random (RE) & \cmark & 0.83 & \best{31.64} & 5.00 & 0.46 \\
FBE~\cite{yamauchi1997frontier} & \cmark & 5.00 & 65.38 & 11.67 & 3.50 \\
CLIP-H~\cite{xiao2025uavon} & \cmark & 5.83 & 47.19 & 13.33 & 4.34 \\
AOA-F~\cite{xiao2025uavon} & \cmark & 7.50 & 47.90 & 17.50 & 4.15 \\
L3MVN-Z~\cite{yu2023l3mvn} & \cmark & 9.17 & 62.01 & 15.83 & 7.37 \\
TRAVEL~\cite{wang2025openuav} & \xmark & 7.48 & 55.75 & 14.17 & 5.54 \\
APEX~\cite{zhang2026apex} & \xmark & \second{13.33} & 54.59 & 20.00 & \second{10.14} \\
\midrule
SPF~\cite{hu2025spf} & \cmark & 8.33 & 44.82 & \second{21.67} & 5.12 \\
Fly0~\cite{xu2026fly0} & \cmark & 11.67 & 42.35 & 19.17 & 8.46 \\
\textbf{\ours (ours)} & \cmark & \best{18.33} & \second{38.71} & \best{27.50} & \best{13.92} \\
\bottomrule
\end{tabular}%
}
\end{table}

\begin{table}[t]
\centering
\caption{\textbf{Results on AerialVLN-S.} Supervised baselines are trained on AerialVLN-S, and the zero-shot baselines are copied from LookasideVLN~\cite{ning2026lookaside}. SR uses a 20\,m radius.}
\label{tab:aerialvln}
\small
\setlength{\tabcolsep}{3.5pt}
\resizebox{\linewidth}{!}{%
\begin{tabular}{l l c c c c}
\toprule
& & \multicolumn{2}{c}{Val Seen} & \multicolumn{2}{c}{Val Unseen} \\
\cmidrule(lr){3-4}\cmidrule(lr){5-6}
Method & VLM & SR$\uparrow$ & NE$\downarrow$ & SR$\uparrow$ & NE$\downarrow$ \\
\midrule
Seq2Seq~\cite{anderson2018vln} & -- & 4.8 & 146.0 & 2.3 & 218.9 \\
CMA~\cite{krantz2020vlnce} & -- & 3.0 & 121.0 & 3.2 & 172.1 \\
LAG~\cite{liu2023aerialvln} & -- & 7.2 & 90.2 & 5.1 & 127.9 \\
\midrule
NavGPT~\cite{zhou2024navgpt} & GPT-4 & 0.0 & 163.5 & 0.0 & 82.1 \\
MapGPT~\cite{chen2024mapgpt} & GPT-4V & 2.1 & 124.9 & 0.0 & 107.0 \\
STMR~\cite{gao2024stmr} & GPT-4o & 12.6 & 96.3 & 10.8 & 119.5 \\
CityNavAgent~\cite{zhang2025citynavagent} & GPT-4V & 13.9 & 80.8 & 11.7 & \best{60.2} \\
LookasideVLN~\cite{ning2026lookaside} & Qwen2.5-VL-72B & \second{14.7} & \second{77.1} & \second{12.6} & 100.9 \\
\midrule
\textbf{\ours (ours)} & Qwen3-VL-8B & \best{16.2} & \best{72.5} & \best{14.1} & \second{68.4} \\
\bottomrule
\end{tabular}%
}
\end{table}

\paragraph{Metrics.}
We report Success Rate (SR), Oracle SR (OSR), Navigation Error (NE), success weighted by path length (SPL)~\cite{anderson2018eval}, Collision Rate (CR), and Flight Time (FT).
Following OnFly~\cite{zheng2026onfly}, SR uses a 5\,m threshold, and an episode ends at the first collision.
We add four observation metrics.
\textbf{Viewpoint Success Rate (VSR)} requires all four checks in \cref{fig:overview}: the episode is collision-free, at least 30\% of the target is unoccluded and in view, the stop lies inside the ground-truth viewpoint region, and the yaw error is at most $20^\circ$.
\textbf{Target Visibility Rate (TVR)} is the ratio of episodes where the target is visible at the stop.
\textbf{Relation Satisfaction Rate (RSR)} checks whether the stop lies in the correct relation sector.
\textbf{Yaw Error (YE)} is the mean absolute angle between the heading and the target direction.
We also count VLM calls per episode.

\paragraph{Baselines and reproduction.}
We compare with TypeFly~\cite{chen2023typefly}, PIVOT~\cite{nasiriany2024pivot}, SPF~\cite{hu2025spf}, SPF w/ planner, Fly0~\cite{xu2026fly0}, and OnFly~\cite{zheng2026onfly}.
SPF and Fly0 run from their official code.
TypeFly and PIVOT follow the unified interface of OnFly, with added stop signals.
SPF w/ planner adds Ego-Planner~\cite{zhou2021egoplanner} to SPF, as in OnFly.
OnFly had not released its code or benchmark, so we re-implement it from the paper and mark it with $\dagger$.
All methods use the same VLM, camera, speed limit, and time limit.

\paragraph{Implementation.}
We use Qwen3-VL-8B-Instruct~\cite{bai2025qwen3vl} as the default VLM on one RTX 3090 Ti, and simulation and the planner run on a second GPU.
The camera has a $90^\circ$ FOV and $640\times480$ resolution, the maximum speed is 2.0\,m/s, and each episode has a 90\,s limit.
We set $\delta=0.6$\,m, $\epsilon_p=1.0$\,m, and $\epsilon_\psi=15^\circ$.

\begin{table}[t]
\centering
\caption{\textbf{Ablation of the main modules on \bench.} A cross removes one module from the full model. Without the SVG, the planner receives an object point. Without PVP, Ego-Planner with yaw interpolation executes the SVG.}
\label{tab:abl}
\small
\setlength{\tabcolsep}{2.6pt}
\resizebox{\linewidth}{!}{%
\begin{tabular}{c c c c c c | c c c c c}
\toprule
SVG & Lock & Score & Search & Verify & PVP & SR$\uparrow$ & VSR$\uparrow$ & RSR$\uparrow$ & CR$\downarrow$ & VLM calls$\downarrow$ \\
\midrule
\xmark & \cmark & \cmark & \cmark & \cmark & \cmark & 63.0 & 27.5 & 33.8 & 4.3 & 6.2 \\
\cmark & \xmark & \cmark & \cmark & \cmark & \cmark & 71.2 & 53.8 & 77.0 & 2.6 & 31.4 \\
\cmark & \cmark & \xmark & \cmark & \cmark & \cmark & 70.4 & 44.7 & 47.5 & 3.9 & 6.5 \\
\cmark & \cmark & \cmark & \xmark & \cmark & \cmark & 67.9 & 54.1 & 77.5 & 2.4 & 9.7 \\
\cmark & \cmark & \cmark & \cmark & \xmark & \cmark & \second{72.0} & \second{56.4} & 74.2 & \second{2.1} & \best{3.8} \\
\cmark & \cmark & \cmark & \cmark & \cmark & \xmark & 71.3 & 52.7 & \second{78.2} & 3.0 & 6.0 \\
\midrule
\cmark & \cmark & \cmark & \cmark & \cmark & \cmark & \best{74.5} & \best{61.3} & \best{79.6} & \best{2.1} & \second{5.9} \\
\bottomrule
\end{tabular}%
}
\end{table}

\begin{table}[t]
\centering
\caption{\textbf{Planner comparison on \bench.} All planners receive the same SVG. ``+yaw'' interpolates the yaw after planning. Time is measured on one RTX 3090 Ti.}
\label{tab:planner}
\small
\setlength{\tabcolsep}{3pt}
\resizebox{\linewidth}{!}{%
\begin{tabular}{l c c c c c}
\toprule
Planner & SR$\uparrow$ & VSR$\uparrow$ & CR$\downarrow$ & YE($^\circ$)$\downarrow$ & Time(ms)$\downarrow$ \\
\midrule
Ego-Planner~\cite{zhou2021egoplanner} & 70.6 & 38.9 & 2.6 & 46.2 & 3.5 \\
Ego-Planner + yaw & \second{71.3} & \second{52.7} & 3.0 & 14.8 & 3.8 \\
Fast-Planner~\cite{zhou2019fastplanner} + yaw & 69.8 & 51.4 & 3.4 & \second{13.5} & 12.6 \\
YOPO~\cite{lu2024yopo} & 70.9 & 40.3 & \second{2.5} & 45.1 & \second{1.9} \\
\midrule
\textbf{PVP (ours)} & \best{74.5} & \best{61.3} & \best{2.1} & \best{9.8} & \best{1.8} \\
\bottomrule
\end{tabular}%
}
\end{table}

\begin{figure*}[t]
  \centering
  \includegraphics[width=\textwidth]{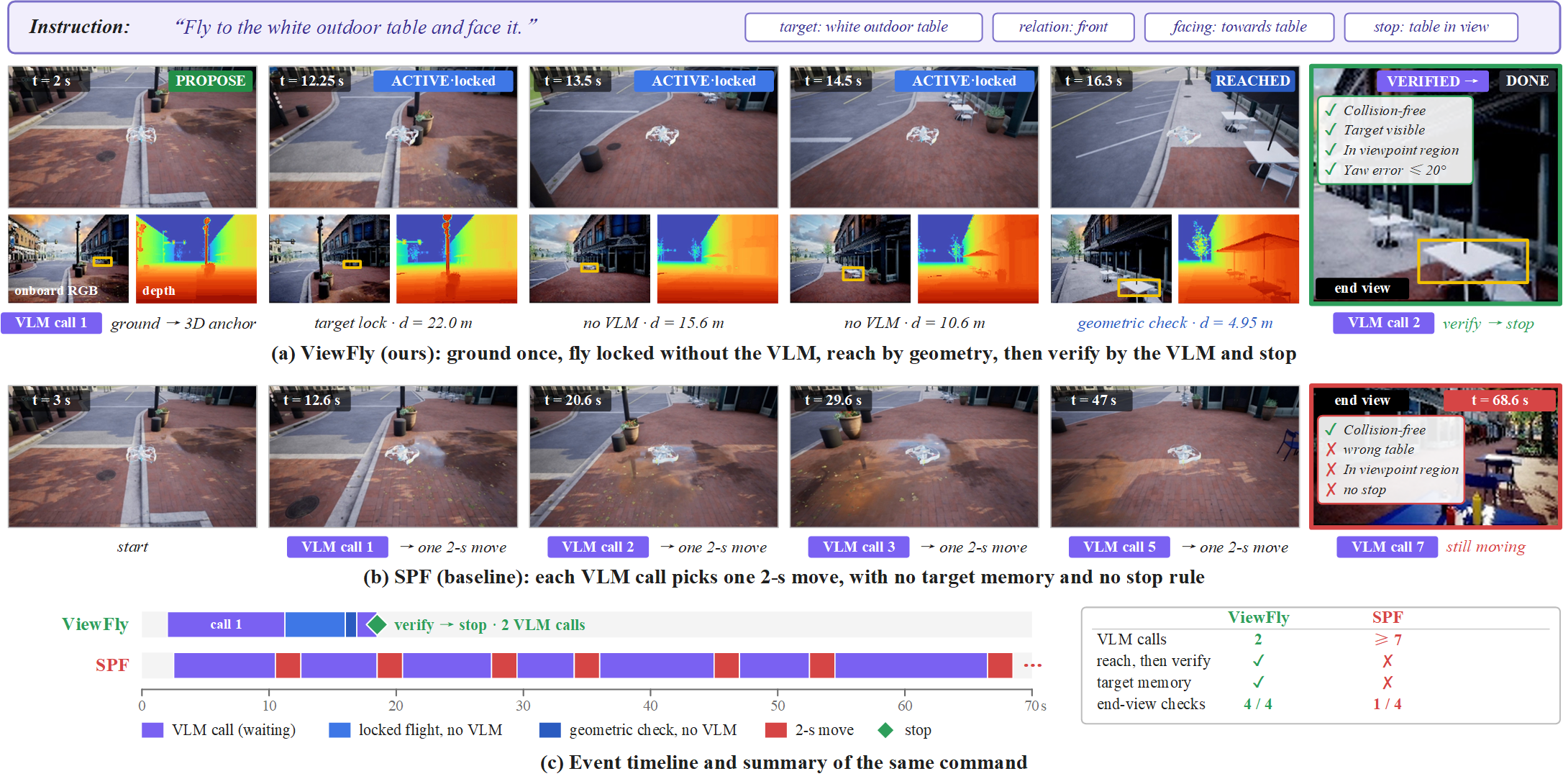}
  \vspace{-0.8em}
  \caption{\textbf{One run in Downtown West} from the same pose and instruction.
  (a) \ours grounds and locks the table (yellow box), flies without the VLM, and verifies the view with a second call.
  (b) SPF calls the VLM for every 2\,s move and ends near a wrong table.
  (c) Event timeline and summary.}
  \label{fig:run}
\end{figure*}

\subsection{Main Results on \bench}
\label{sec:main}

\Cref{tab:main} shows the main results.
SPF has a high OSR but a low SR, as it often passes the target without stopping there.
Adding a planner cuts its collision rate from 40.5\% to 5.3\% and raises SR to 39.6\%, but its flight time grows, and its VSR stays below 20\%.
Fly0 and OnFly$^\dagger$ reach high SR because they plan toward a verified 3D point, but their VSR stays low, since they often stop too close or face away.
Compared with OnFly$^\dagger$, \ours improves SR from 64.8\% to 74.5\% and VSR from 31.4\% to 61.3\%, and it reduces the yaw error from $48.3^\circ$ to $9.8^\circ$.
TypeFly and PIVOT choose skills or image points without depth, so they collide in over 60\% of the episodes.
\ours also achieves the highest TVR (88.4\%) and RSR (79.6\%) and the shortest flight time (24.6\,s), since it flies straight to one viewpoint instead of approaching the object and turning.

\begin{figure*}[t]
  \centering
  \includegraphics[width=\textwidth]{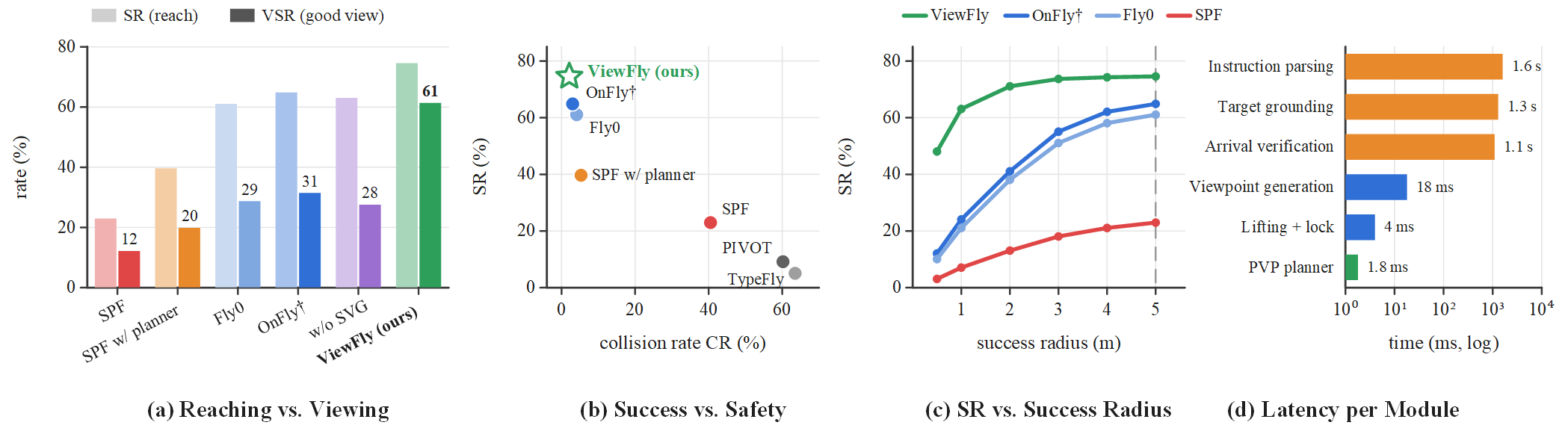}
  \vspace{-1.6em}
  \caption{\textbf{Analysis on \bench.}
  (a) SR and VSR, where w/o SVG is the object-point variant in \cref{tab:abl}.
  (b) SR against the collision rate.
  (c) SR under different success radii, where the dashed line marks the 5\,m protocol.
  (d) Latency of each module of \ours on a log scale.}
  \label{fig:analysis}
\end{figure*}

\subsection{Results on UAV-ON and AerialVLN-S}
\label{sec:public}

\Cref{tab:uavon} reports UAV-ON.
All prior methods stay below 15\% SR, mostly due to bad stops and collisions~\cite{xiao2025uavon}.
With search viewpoints and verification, \ours achieves the best SR, OSR, and SPL, and its SR of 18.33\% is higher than the 13.33\% of the trained APEX.
The random agent has the lowest NE only because it rarely leaves the start area.

\Cref{tab:aerialvln} reports AerialVLN-S, where each landmark of the long route description becomes a subgoal.
The supervised Seq2Seq~\cite{anderson2018vln}, CMA~\cite{krantz2020vlnce}, and LAG~\cite{liu2023aerialvln} agents are trained on this dataset, yet they reach at most 7.2\% SR on Val Seen and 5.1\% on Val Unseen, which shows how hard it is to learn long aerial routes from limited data.
\ours achieves the best SR on both splits and the lowest NE on Val Seen, although it uses an 8B VLM, while LookasideVLN relies on Qwen2.5-VL-72B~\cite{bai2025qwen25vl}.
Fly0 uses its own AerialVLN subset and protocol~\cite{xu2026fly0}, so we do not compare with it here.

\subsection{Qualitative Results}
\label{sec:qual}

\Cref{fig:run} compares \ours and SPF on the same instruction.
\ours grounds ``white outdoor table'' once at $t{=}2$\,s, locks the anchor, and tracks it without the VLM while the distance to the goal drops from 22.0\,m to 4.95\,m.
The goal is reached by the geometric check, and a second VLM call verifies the view, so the episode stops with all four checks passed.
SPF instead waits for the VLM before every 2\,s move, keeps no memory of the target, and is still moving near a wrong table after 68.6\,s.
In \cref{fig:run}c, \ours stops after two VLM calls, while SPF has made at least seven.

\subsection{Ablation Studies}
\label{sec:ablation}

\Cref{tab:abl} removes one main module of \ours at a time on the full \bench, while the others stay unchanged.
The SVG is the most important module: with an object point instead, VSR falls from 61.3\% to 27.5\%, RSR from 79.6\% to 33.8\%, and the collision rate doubles because the goal may lie next to an obstacle, while SR drops much less, so reaching the target and observing it well are different goals.
Without the target lock of \cref{eq:lock}, the VLM grounds the target after every replanning step, so calls grow from 5.9 to 31.4 per episode and each new box makes the goal jitter.
Replacing the score of \cref{eq:score} with the nearest collision-free candidate ignores visibility, relation, and clearance, which reduces VSR to 44.7\% and RSR to 47.5\%.
Without search viewpoints, the UAV relies on repeated VLM cues, so SR decreases to 67.9\% and the number of calls increases to 9.7.
Removing verification saves two calls, but wrong targets and wrong sides are no longer caught before the stop.
Replacing PVP with Ego-Planner and yaw interpolation reduces VSR to 52.7\%.
\Cref{tab:planner} further compares planners under the same SVG.
Position-only planners keep a similar SR but lose much of the VSR, and post-hoc yaw interpolation often turns late or loses the target behind obstacles.
PVP optimizes terminal yaw and visibility jointly and achieves the best VSR and yaw error with the lowest latency.

\subsection{VLM Calls and Efficiency}
\label{sec:calls}

A VLM call takes 1.1 to 1.6\,s on our GPU (\cref{fig:analysis}d), so the number of calls sets both latency and cost.
SPF calls the VLM at every step, OnFly$^\dagger$ runs a decision agent and a monitoring agent at fixed rates, and Fly0 grounds once per target and again after replanning.
\ours calls it only on the events of \cref{alg:lifecycle} (\cref{fig:run}c) and needs 5.9 calls per episode, compared with 52.0 for OnFly$^\dagger$ and 24.6 for SPF.
Between these events, only the anchor update and PVP run, and each takes a few milliseconds, so the control loop never waits for the VLM.

\subsection{Analysis}
\label{sec:analysis}

\Cref{fig:analysis} summarizes the main trends.
In (a), VSR is less than half of SR for Fly0, OnFly$^\dagger$, and the object-point variant of \ours, whereas 82\% of the successful stops of \ours also give a good view.
In (b), methods that plan to a 3D point already reach a low collision rate, and \ours combines the highest SR with the lowest collision rate.
In (c), \ours keeps 63.0\% SR at a 1\,m radius, while Fly0 and OnFly$^\dagger$ stay below 25\%, because \ours stops at a defined viewpoint rather than anywhere near the object.
In (d), each VLM call takes more than one second, whereas lifting, viewpoint generation, and PVP take at most 18\,ms, which explains why \ours calls the VLM only on events.

%% file: sec/5_conclusion.tex
\section{Conclusion}
\label{sec:conclusion}

We presented \ours, a zero-shot AVLN framework that changes the navigation goal from where the target is to where it should be observed.
The semantic viewpoint goal combines a viewing position, a terminal yaw, a viewing distance, a relation, and a safety radius, so that a frozen VLM decides what to observe and geometry decides where to observe it from.
Target and search viewpoints share the same goal form, and a viewpoint lifecycle calls the VLM only at parsing, grounding, low confidence, and verification.
A privileged viewpoint planner, the only trained part, learns terminal yaw and visibility from simulated costs without any language data or expert trajectory.
On \bench, \ours achieves 74.5\% SR and 61.3\% VSR with only 5.9 VLM calls per episode, and it also achieves the best success rate on UAV-ON and AerialVLN-S.

%% file: sec/X_suppl.tex
This supplementary material complements the main paper and is accompanied by a supplementary video.
\Cref{supp:sec:paradigm} compares the goal forms of zero-shot navigation methods.
\Cref{supp:sec:method} gives method details, including the notation, the prompts, the relation sectors, the full viewpoint lifecycle, and the architecture of the planner.
\Cref{supp:sec:bench} describes \bench.
\Cref{supp:sec:impl} lists implementation details.
\Cref{supp:sec:results} reports further quantitative results.
\Cref{supp:sec:qual} presents five \bench episodes of \ours, one per task category, and four real-world flights, describes the supplementary video, and discusses failure modes.

\section{Goal Forms of Zero-Shot Navigation}
\label{supp:sec:paradigm}

\begin{table*}[t]
\centering
\caption{\textbf{Comparison of zero-shot navigation methods by goal representation.}
``Goal'' is what the semantic module hands to the controller.
``Depth check'' means the goal is verified against geometry.
``Yaw'' means terminal heading is part of the goal.
``Relation'' means relations such as ``left front of'' are modeled.
``Search'' means the method handles targets out of view.
``Code'' is the public code status in Nov.\ 2026.
VLM calls are per episode.}
\label{supp:tab:paradigm}
\small
\setlength{\tabcolsep}{4pt}
\resizebox{\textwidth}{!}{%
\begin{tabular}{l l l c c c c c l c}
\toprule
Method & Venue & Goal & Domain & Depth check & Yaw & Relation & Search & VLM calls & Code \\
\midrule
TypeFly~\cite{chen2023typefly} & arXiv'23 & skill sequence & aerial & \xmark & \xmark & \xmark & \xmark & per skill & \cmark \\
PIVOT~\cite{nasiriany2024pivot} & ICML'24 & selected 2D point & general & \xmark & \xmark & \xmark & \xmark & every step & \cmark \\
SPF~\cite{hu2025spf} & CoRL'25 & 2D waypoint + step & aerial & \xmark & \xmark & implicit & \cmark & every step & \cmark \\
CityNavAgent~\cite{zhang2025citynavagent} & ACL'25 & landmark waypoint & aerial & \xmark & \xmark & \xmark & \xmark & every step & \cmark \\
LookasideVLN~\cite{ning2026lookaside} & CVPR'26 & landmark waypoint & aerial & \xmark & \xmark & direction cue & \xmark & every step & -- \\
Fly0~\cite{xu2026fly0} & arXiv'26 & 3D object point & aerial & \cmark & \xmark & implicit & \xmark & per target & \cmark \\
OnFly~\cite{zheng2026onfly} & arXiv'26 & verified 3D point & aerial & \cmark & \xmark & implicit & \xmark & two fixed rates & \xmark \\
SoraNav~\cite{song2026soranav} & IROS'26 & annotated 3D point & aerial & \cmark & partial & \xmark & \cmark & per prompt round & -- \\
MSGNav~\cite{huang2026msgnav} & CVPR'26 & visible viewpoint & ground & \cmark & \xmark & \xmark & \cmark & per step & -- \\
\midrule
\textbf{\ours (ours)} & -- & semantic viewpoint goal & aerial & \cmark & \cmark & \cmark & \cmark & event-triggered & planned \\
\bottomrule
\end{tabular}%
}

\end{table*}

\Cref{supp:tab:paradigm} complements \cref{sec:related} of the main paper.
Action-centric methods hand a skill or a 2D image point to the controller, and object-centric methods hand a 3D point.
Only \ours hands over a full viewpoint that specifies the terminal yaw, the viewing distance, and the language relation, and only \ours calls the VLM on events rather than at every step or at a fixed rate.

\section{Method Details}
\label{supp:sec:method}

\begin{table}[t]
\centering
\caption{\textbf{Notation} used in \cref{sec:method} of the main paper. Bold symbols are vectors, and the subscripts $t$, $k$, and $j$ index time steps, subgoals, and motion primitives. Equation numbers refer to the main paper.}
\label{supp:tab:notation}
\small
\setlength{\tabcolsep}{3pt}
\resizebox{\linewidth}{!}{%
\begin{tabular}{l l}
\toprule
Symbol & Meaning \\
\midrule
$I_t, D_t, \mathbf{s}_t$ & RGB image, depth image, and state $(\mathbf{p}_t, \psi_t, \mathbf{v}_t)$ at time $t$ \\
$L$, $q_k=(o_k,r_k,f_k,\sigma_k)$ & instruction; $k$-th subgoal (target, relation, facing, stop) \\
$g=\langle\mathbf{p},\psi,\rho,r\rangle$ & semantic viewpoint goal (\cref{eq:svg}) \\
$\mathbf{m}=(\delta,\kappa,c)$ & meta fields: safety radius, type, confidence \\
$\mathbf{b}, c_g$ & 2D box and grounding score returned by the VLM \\
$\bm{\mu}_o, \mathbf{e}_o, \mathcal{P}_o$ & 3D anchor, extent, and lifted object points (\cref{eq:lift}) \\
$\chi_t, \gamma, \zeta$ & observation flag, refinement rate, decay rate (\cref{eq:lock}) \\
$\mathbf{R}_o, \alpha_r, \beta_r$ & object frame; azimuth and elevation of relation $r$ \\
$V_i, R_i, \Sigma_i, C_i$ & visibility, relation fit, clearance, path cost (\cref{eq:score}) \\
$G_j, H_j$ & unknown-cell gain and cue alignment of a search candidate \\
$\eta, c_{\min}$ & hysteresis margin, confidence threshold \\
$\epsilon_p, \epsilon_\psi$ & position and yaw thresholds of \textsc{Reached} \\
$\mathbf{s}_{T,j}, \psi_{T,j}, \hat{s}_j$ & end state, terminal yaw, and score of primitive $j$ \\
$J(\tau_j)$, $\mathrm{sg}[\cdot]$ & privileged trajectory cost (\cref{eq:cost}); stop-gradient \\
\bottomrule
\end{tabular}%
}
\end{table}

\paragraph{Notation.}
\Cref{supp:tab:notation} summarizes the symbols of \cref{sec:method}.
All goals and states are expressed in the world frame, except that the planner receives the goal and the state in the body frame of the UAV.

\paragraph{Fields of the SVG.}
Each field of \cref{eq:svg} is consumed by exactly one part of the system.
The position $\mathbf{p}$ and the yaw $\psi$ are terminal constraints of the planner.
The distance $\rho$ sets the ring radius in \cref{eq:shell}.
The relation $r$ sets the sector in \cref{eq:rel}.
The safety radius $\delta$ filters candidates and shapes the collision cost.
The type $\kappa$ and the confidence $c$ drive the lifecycle.

\paragraph{Prompts.}
All prompts ask for strict JSON, so that every answer can be checked before it is used.
If the output cannot be parsed, we query the VLM once more with the same prompt.
\begin{lstlisting}[float=t,caption={Instruction parsing (once per instruction).}]
You are the planner of a UAV. Split the instruction
into ordered subgoals. Each subgoal has:
 "target": noun phrase of the object to observe,
 "relation": one of [front, left-front, left, left-back,
   back, right-back, right, right-front, above, below,
   approach],
 "facing": "towards target", a named face, or null,
 "stop": short stop condition, e.g. "keep pole centered",
 "distance_m": number or null.
Instruction: {L}
\end{lstlisting}
\begin{lstlisting}[float=t,caption={Target grounding (new subgoal or low confidence).}]
Image: {I_t}. Subgoal: {q_k}.
If the target is visible, return {"visible": true,
 "box": [x1,y1,x2,y2], "score": float,
 "front_point": [u,v] or null}.
Otherwise return {"visible": false,
 "cue": "left|right|ahead|behind X" or null}.
\end{lstlisting}
\begin{lstlisting}[float=t,caption={Arrival verification (goal reached).}]
Image: {I_t}. Subgoal: {q_k}.
Is the target clearly visible, on the {relation}
side, and does the camera face it?
Return {"verdict": "DONE|ADJUST|RETRY",
 "relation": str or null, "reason": str}.
\end{lstlisting}

\begin{table}[t]
\centering
\caption{\textbf{Relation-to-sector mapping.} Azimuth $\alpha_r$ is measured in the object frame. $0^\circ$ is the front axis. Positive is left. Elevation $\beta_r$ is measured from the horizontal plane. Values are initial settings.}
\label{supp:tab:rel}
\small
\setlength{\tabcolsep}{4pt}
\begin{tabular}{l c c c c}
\toprule
Relation $r$ & $\alpha_r$ & $\Delta\alpha$ & $\beta_r$ & $\Delta\beta$ \\
\midrule
\texttt{front} & $0^\circ$ & $20^\circ$ & $15^\circ$ & $15^\circ$ \\
\texttt{left-front} & $45^\circ$ & $20^\circ$ & $15^\circ$ & $15^\circ$ \\
\texttt{left} & $90^\circ$ & $20^\circ$ & $15^\circ$ & $15^\circ$ \\
\texttt{left-back} & $135^\circ$ & $20^\circ$ & $15^\circ$ & $15^\circ$ \\
\texttt{back} & $180^\circ$ & $20^\circ$ & $15^\circ$ & $15^\circ$ \\
\texttt{right-back} & $-135^\circ$ & $20^\circ$ & $15^\circ$ & $15^\circ$ \\
\texttt{right} & $-90^\circ$ & $20^\circ$ & $15^\circ$ & $15^\circ$ \\
\texttt{right-front} & $-45^\circ$ & $20^\circ$ & $15^\circ$ & $15^\circ$ \\
\texttt{above} & any & $180^\circ$ & $75^\circ$ & $15^\circ$ \\
\texttt{below} & any & $180^\circ$ & $-30^\circ$ & $15^\circ$ \\
\texttt{approach} & $0^\circ$ & $60^\circ$ & $15^\circ$ & $30^\circ$ \\
\bottomrule
\end{tabular}
\end{table}

\begin{table}[t]
\centering
\caption{\textbf{Viewpoint lifecycle.} Events that change an SVG and the resulting actions. The states follow the bottom row of \cref{fig:overview}. Only events marked with \textbf{V} call the VLM.}
\label{supp:tab:lifecycle}
\small
\setlength{\tabcolsep}{3pt}
\resizebox{\linewidth}{!}{%
\begin{tabular}{l l l c}
\toprule
Event & Transition & Action & VLM \\
\midrule
New subgoal starts & -- $\rightarrow$ \textsc{Propose} & ground target or get cue & \textbf{V} \\
Goal passes checks & \textsc{Propose} $\rightarrow$ \textsc{Active}$\cdot$locked & send to planner & -- \\
Anchor update moves goal & \textsc{Active} $\rightarrow$ \textsc{Active} & refine with hysteresis & -- \\
Confidence below $c_{\min}$ & \textsc{Active} $\rightarrow$ \textsc{Propose} & re-ground & \textbf{V} \\
Planner infeasible & \textsc{Active} $\rightarrow$ \textsc{Propose} & next best candidate & -- \\
Target seen during search & \textsc{srch} $\rightarrow$ \textsc{tgt} & promote, no new call & -- \\
Search goal reached & \textsc{Reached} $\rightarrow$ \textsc{Propose} & ground again & \textbf{V} \\
Target goal reached & \textsc{Active} $\rightarrow$ \textsc{Reached} & verify & \textbf{V} \\
Verifier says \textsc{done} & \textsc{Reached} $\rightarrow$ \textsc{Verified} $\rightarrow$ \textsc{Done} & next subgoal or stop & -- \\
Verifier says \textsc{adjust} & \textsc{Reached} $\rightarrow$ \textsc{Propose} & regenerate with new $r$ & -- \\
Verifier says \textsc{retry} & \textsc{Reached} $\rightarrow$ \textsc{Propose} & re-ground & -- \\
\bottomrule
\end{tabular}%
}
\end{table}

\paragraph{Lifecycle.}
\Cref{supp:tab:lifecycle} lists all transitions of \cref{alg:lifecycle}.
\textsc{Reached} is a purely geometric check, so it costs no VLM call by itself.
Only four events call the VLM: a new subgoal, a lost target, a reached search goal, and a reached target goal.
All other transitions, including anchor refinement and goal switching, run on geometry alone.

\paragraph{Planner.}
The planner of \cref{sec:planner} follows the anchored-primitive design of YOPO~\cite{lu2024yopo} but receives a full viewpoint goal instead of a position.
The depth image is downsampled to $96\times160$ and encoded by a small CNN.
The goal fields $(\mathbf{p},\psi,\rho,\delta)$ and the state are transformed into the body frame and encoded by a goal MLP.
The two features are concatenated, and an MLP head predicts, for each of the $3\times5$ primitive anchors in the camera frustum, the end state $\mathbf{s}_{T,j}$, the terminal yaw $\psi_{T,j}$, and the score $\hat{s}_j$.
At deployment, the primitive with the highest score is turned into a quintic position polynomial and a cubic yaw polynomial over a horizon of 2.0\,s, and the planner replans at 10\,Hz.
During training, every primitive is scored by the privileged cost of \cref{eq:cost}, computed from the ESDF and the visibility field of random worlds that contain trees, poles, boxes, walls, and building blocks.
The training goals are produced by our own viewpoint generator around random objects, so that the planner sees the same distribution of goals at training and test time.
Because all cost terms are differentiable with respect to the predicted end state, the gradients of \cref{eq:loss} flow directly into the network, and no expert trajectory or language annotation is needed.

\section{\bench Details}
\label{supp:sec:bench}

\begin{table}[t]
\centering
\caption{\textbf{\bench composition.} The example scene of each category is the scene of the episode shown in \cref{supp:fig:ep1,supp:fig:ep2,supp:fig:ep3,supp:fig:ep4,supp:fig:ep5}.}
\label{supp:tab:bench}
\small
\setlength{\tabcolsep}{4pt}
\resizebox{\linewidth}{!}{%
\begin{tabular}{l c c c l}
\toprule
Category & Episodes & Avg.\ path (m) & Ins.\ len. & Example scene \\
\midrule
OBJ & 120 & 38.5 & 8.1 & Assetsville Town \\
REL & 180 & 41.2 & 12.6 & Rural Cabin \\
OBS & 90 & 35.7 & 13.4 & Power Plant \\
SRH & 120 & 56.3 & 11.8 & Factory \\
MUL & 90 & 72.9 & 24.5 & Downtown West \\
\midrule
Total & 600 & 47.6 & 14.2 & 6 scenes \\
\bottomrule
\end{tabular}%
}
\end{table}

\begin{table}[t]
\centering
\caption{\textbf{Benchmark comparison.} Ins.\ Len.\ is the average instruction length in words. ``View GT'' means the benchmark labels a goal viewpoint region with heading. ``Public'' means the test set is released. Statistics of prior benchmarks are from the original papers.}
\label{supp:tab:benchcmp}
\small
\setlength{\tabcolsep}{3pt}
\resizebox{\linewidth}{!}{%
\begin{tabular}{l c c c c c c}
\toprule
Benchmark & Scenes & Episodes & Ins.\ Len. & Categories & View GT & Public \\
\midrule
AerialVLN-S~\cite{liu2023aerialvln} & 17 & 8,446 & 83 & route & \xmark & \cmark \\
UAV-ON~\cite{xiao2025uavon} & 14 & 1,270 obj. & short & object & \xmark & \cmark \\
SPF bench~\cite{hu2025spf} & sim+real & 34 prompts & 5--15 & 6 & \xmark & \cmark \\
OnFly bench~\cite{zheng2026onfly} & 10 & 150 & short & 3 & \xmark & \xmark \\
\midrule
\textbf{\bench (ours)} & 6 & 600 & 14.2 & 5 & \cmark & planned \\
\bottomrule
\end{tabular}%
}
\end{table}

\paragraph{Scenes.}
\bench uses six Unreal Engine scenes in AirSim.
Rural Cabin, Assetsville Town, Downtown West, and Utopian City are outdoor scenes with streets, vehicles, vegetation, and pedestrians.
Power Plant and Factory are indoor scenes, which test tight spaces and long occlusions.

\paragraph{Ground-truth viewpoint region.}
For each episode, annotators place the target and select the relation.
We then compute the region of poses that satisfy the relation sector, the 2--8\,m distance range, and a clear line of sight to the target.
VSR checks the stop pose against this region, and it additionally requires a collision-free episode, at least 30\% of the target unoccluded and in view, and a yaw error of at most $20^\circ$.
Visibility is computed by ray casting from the camera to the vertices of the target mesh.

\section{Implementation Details}
\label{supp:sec:impl}

\begin{table}[t]
\centering
\caption{\textbf{Hyperparameters.}}
\label{supp:tab:hparam}
\small
\resizebox{\linewidth}{!}{%
\begin{tabular}{l l}
\toprule
Parameter & Value \\
\midrule
VLM & Qwen3-VL-8B-Instruct, bf16 \\
Image size & $640\times480$, FOV $90^\circ$ \\
Anchor update rate $\gamma$, decay $\zeta$ & 0.2, 0.5\,s$^{-1}$ \\
Confidence threshold $c_{\min}$ & 0.3 \\
Hysteresis margin $\eta$ & 0.1 \\
Distance range $[\rho_{\min}, \rho_{\max}]$ & [2, 15]\,m \\
Score weights $w_v, w_r, w_s, w_c$ & 1.0, 1.0, 0.5, 0.3 \\
Search weights $w_g, w_h$ & 1.0, 0.8 \\
$\omega_\alpha, \omega_\beta$ & $25^\circ$, $20^\circ$ \\
Safety radius $\delta$ & 0.6\,m \\
Arrival $\epsilon_p$, $\epsilon_\psi$ & 1.0\,m, $15^\circ$ \\
Primitives $M$ & $3\times5$ \\
Planner horizon & 2.0\,s \\
Depth input & $96\times160$ \\
Cost weights $\lambda_{\text{col}},\lambda_{\text{sm}},\lambda_{\text{g}},\lambda_{\psi},\lambda_{\text{vis}},\lambda_{\text{dyn}}$ & 10, 0.1, 1, 1, 2, 1 \\
Score weight $\lambda_{\text{sc}}$ & 1.0 \\
Training & 2$\times$RTX 3090 Ti, 14\,h \\
Max speed / acceleration & 2.0\,m/s / 2.0\,m/s$^2$ \\
Episode limit (flight time) & 90\,s \\
\bottomrule
\end{tabular}%
}
\end{table}

\Cref{supp:tab:hparam} lists all settings used in the experiments.
All baselines share the camera, the speed limit, the episode limit, and the VLM with \ours.
The simulator pauses during each VLM call, so the episode limit and the flight time (FT) count flight time only, and the cost of the VLM is measured by the number of calls.

\section{More Results}
\label{supp:sec:results}

\begin{figure*}[t]
  \centering
  \includegraphics[width=\textwidth]{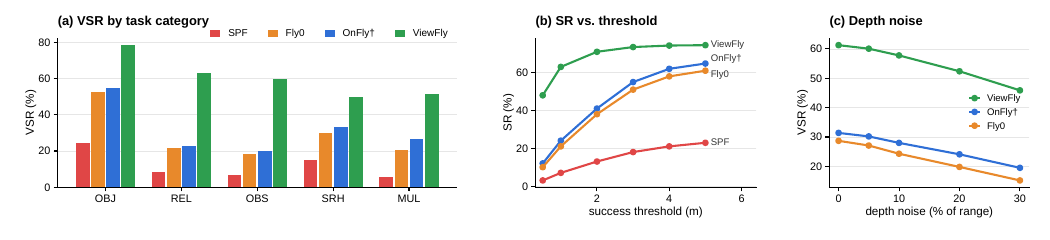}
  \vspace{-1.8em}
  \caption{\textbf{Further analysis on \bench.}
  (a) VSR by task category.
  (b) SR under different success thresholds. \ours keeps high SR even at tight thresholds, because it stops at a defined viewpoint.
  (c) VSR under depth noise. Viewpoint scoring uses many object points, so it degrades gracefully.
}
  \label{supp:fig:analysis}
\end{figure*}

\begin{table}[t]
\centering
\caption{\textbf{VSR (\%) by task category on \bench.} Same data as \cref{supp:fig:analysis}a.}
\label{supp:tab:category}
\small
\setlength{\tabcolsep}{4pt}
\begin{tabular}{l c c c c c c}
\toprule
Method & OBJ$\uparrow$ & REL$\uparrow$ & OBS$\uparrow$ & SRH$\uparrow$ & MUL$\uparrow$ & Avg.$\uparrow$ \\
\midrule
SPF~\cite{hu2025spf} & 24.6 & 8.3 & 6.7 & 15.0 & 5.8 & 12.1 \\
Fly0~\cite{xu2026fly0} & 52.5 & 21.7 & 18.3 & 30.0 & 20.8 & 28.7 \\
OnFly$^\dagger$~\cite{zheng2026onfly} & \second{55.0} & \second{22.5} & \second{20.0} & \second{33.3} & \second{26.7} & \second{31.4} \\
\midrule
\textbf{\ours} & \best{78.3} & \best{63.3} & \best{60.0} & \best{50.0} & \best{51.7} & \best{61.3} \\
\bottomrule
\end{tabular}
\end{table}

\begin{table}[t]
\centering
\caption{\textbf{Ablation on viewpoint scoring} (\cref{eq:score}). ``VLM pick'' lets the VLM choose among projected candidates, as in PIVOT.}
\label{supp:tab:abl_score}
\small
\setlength{\tabcolsep}{5pt}
\resizebox{\linewidth}{!}{%
\begin{tabular}{l c c c c}
\toprule
Scoring & VSR$\uparrow$ & TVR$\uparrow$ & RSR$\uparrow$ & CR$\downarrow$ \\
\midrule
Random candidate & 35.2 & 62.4 & 51.0 & 3.9 \\
VLM pick & 47.8 & 75.3 & 68.2 & 3.1 \\
w/o visibility $V$ & 49.3 & 70.1 & 76.8 & 2.3 \\
w/o relation $R$ & 51.5 & 87.2 & 52.4 & \second{2.2} \\
w/o clearance $\Sigma$ & 56.7 & 86.9 & 78.1 & 5.8 \\
w/o cost $C$ & \second{60.4} & \second{88.0} & \best{79.9} & 2.3 \\
\textbf{Full} & \best{61.3} & \best{88.4} & \second{79.6} & \best{2.1} \\
\bottomrule
\end{tabular}%
}
\end{table}

\paragraph{Category, threshold, and depth noise.}
\Cref{supp:fig:analysis}a and \cref{supp:tab:category} break down VSR by category.
The largest gains appear on REL and OBS, which require a relation or a heading that an object point cannot express.
\Cref{supp:fig:analysis}b varies the success threshold, as in \cref{fig:analysis}c of the main paper.
The stops of object-centric methods scatter around the object, so their SR drops quickly below 2\,m.
\Cref{supp:fig:analysis}c adds Gaussian noise to the depth image.
\ours degrades gracefully, because \cref{eq:vis} averages over many object points.

\paragraph{Viewpoint scoring.}
\Cref{supp:tab:abl_score} studies the terms of \cref{eq:score}.
Removing visibility hurts TVR the most, removing the relation term hurts RSR the most, and removing clearance more than doubles the collision rate.
Letting the VLM pick a projected candidate is clearly worse than geometric scoring, which agrees with the weak 3D spatial reasoning of current VLMs~\cite{spatialsky2026}.

\begin{table}[t]
\centering
\caption{\textbf{VLM call strategy}, with the rest of \ours fixed. Same data as \cref{supp:fig:calls}c. ``Every step'' follows SPF. ``Fixed 0.5\,Hz'' follows the monitoring rate of OnFly.}
\label{supp:tab:abl_event}
\small
\setlength{\tabcolsep}{4pt}
\begin{tabular}{l c c c c}
\toprule
Strategy & Calls$\downarrow$ & FT(s)$\downarrow$ & SR$\uparrow$ & VSR$\uparrow$ \\
\midrule
Every step & 36.8 & 48.3 & 68.1 & 55.2 \\
Fixed 1\,Hz & 27.4 & 31.2 & 72.0 & 58.9 \\
Fixed 0.5\,Hz & 14.1 & 27.5 & \second{72.6} & \second{59.4} \\
Fixed 0.2\,Hz & 6.3 & 25.9 & 70.4 & 54.8 \\
Once, no lock update & \best{2.0} & \best{22.9} & 61.7 & 47.0 \\
\textbf{Event-triggered (ours)} & \second{5.9} & \second{24.6} & \best{74.5} & \best{61.3} \\
\bottomrule
\end{tabular}
\end{table}

\begin{table}[t]
\centering
\caption{\textbf{Search ablation on SRH tasks.}}
\label{supp:tab:search}
\small
\setlength{\tabcolsep}{4pt}
\begin{tabular}{l c c c}
\toprule
Search strategy & SR$\uparrow$ & Path (m)$\downarrow$ & Calls$\downarrow$ \\
\midrule
Rotate in place & 28.3 & \best{31.5} & \best{6.8} \\
VLM direction only (SPF-style) & 40.8 & 78.2 & 29.4 \\
Frontier only & 48.3 & 92.6 & 8.7 \\
Frontier + altitude & \second{53.3} & 84.1 & 8.1 \\
\textbf{Frontier + altitude + VLM cue} & \best{60.8} & \second{63.4} & \second{7.2} \\
\bottomrule
\end{tabular}
\end{table}

\begin{table}[t]
\centering
\caption{\textbf{VLM backbones.} Latency is per call on one RTX 3090 Ti.}
\label{supp:tab:abl_vlm}
\small
\setlength{\tabcolsep}{3.5pt}
\begin{tabular}{l c c c}
\toprule
VLM in \ours & SR$\uparrow$ & VSR$\uparrow$ & Lat.(s)$\downarrow$ \\
\midrule
Qwen2.5-VL-7B~\cite{bai2025qwen25vl} & 70.2 & 55.6 & 1.4 \\
Qwen3-VL-4B & 71.8 & 57.9 & \best{0.9} \\
Qwen3-VL-8B (default) & 74.5 & 61.3 & \second{1.3} \\
Qwen3-VL-32B (AWQ) & \best{76.0} & \best{63.8} & 3.2 \\
GPT-4o (API) & \second{75.2} & \second{62.5} & 2.6 \\
\bottomrule
\end{tabular}
\end{table}

\begin{figure*}[t]
  \centering
  \includegraphics[width=\textwidth]{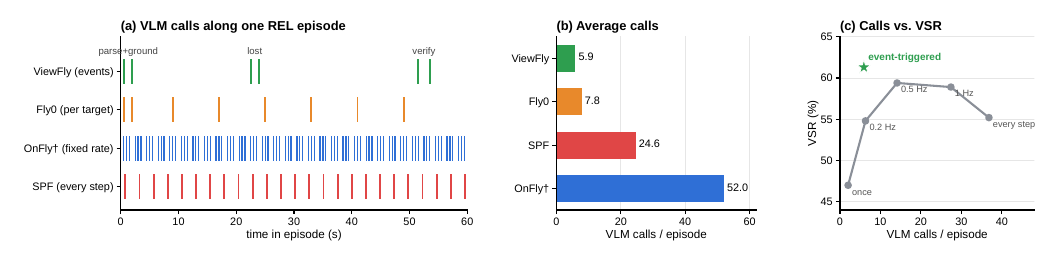}
  \vspace{-1.8em}
  \caption{\textbf{VLM calls.}
  (a) Call times in one REL episode. Each tick is one VLM call.
  \ours calls the VLM only at parsing, grounding, target loss, and verification.
  (b) Average calls per episode on \bench.
  (c) VSR against calls for fixed-rate strategies inside \ours (gray) and our event trigger (star).
}
  \label{supp:fig:calls}
\end{figure*}

\begin{figure*}[p]
  \centering
  \includegraphics[width=0.78\textwidth]{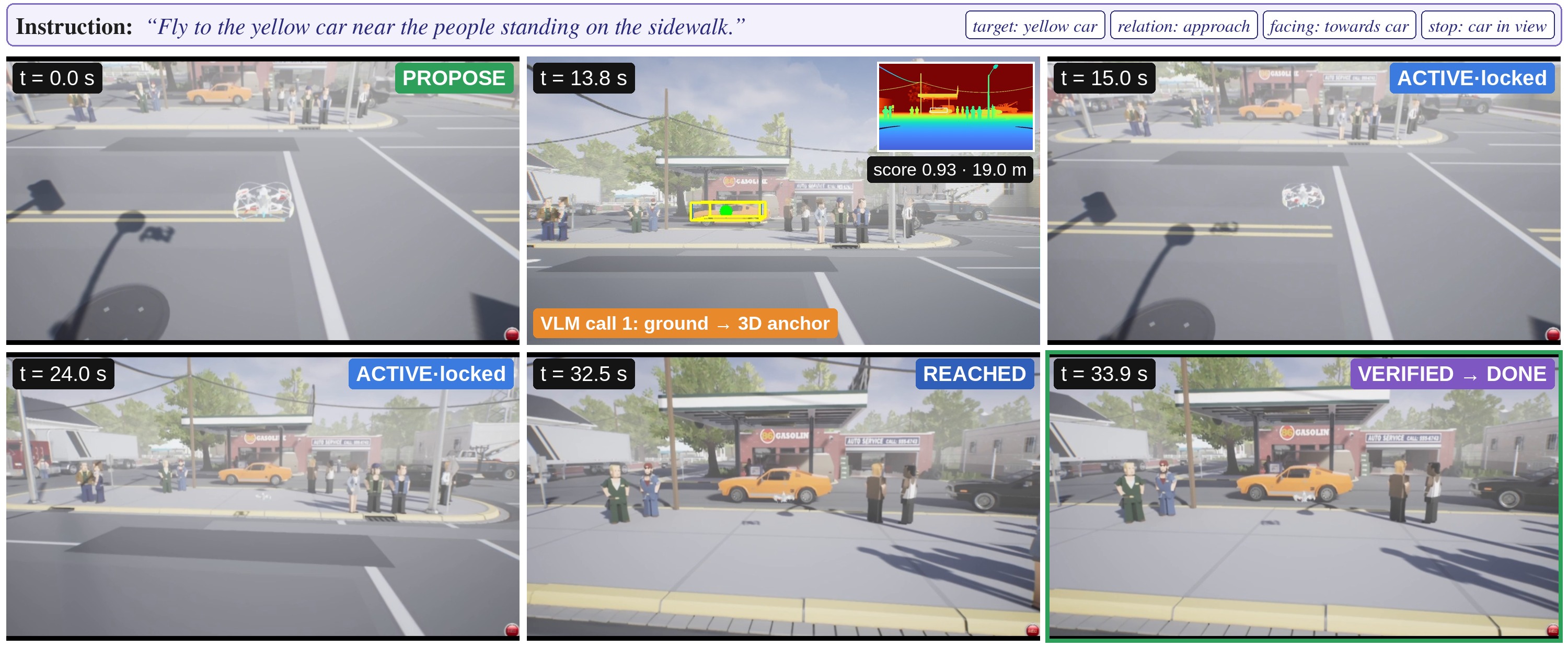}
  \caption{\textbf{OBJ episode in Assetsville Town}. The VLM grounds the yellow car among the pedestrians, and the UAV crosses the street and stops beside the car.}
  \label{supp:fig:ep1}
  \vspace{4pt}
  \includegraphics[width=0.78\textwidth]{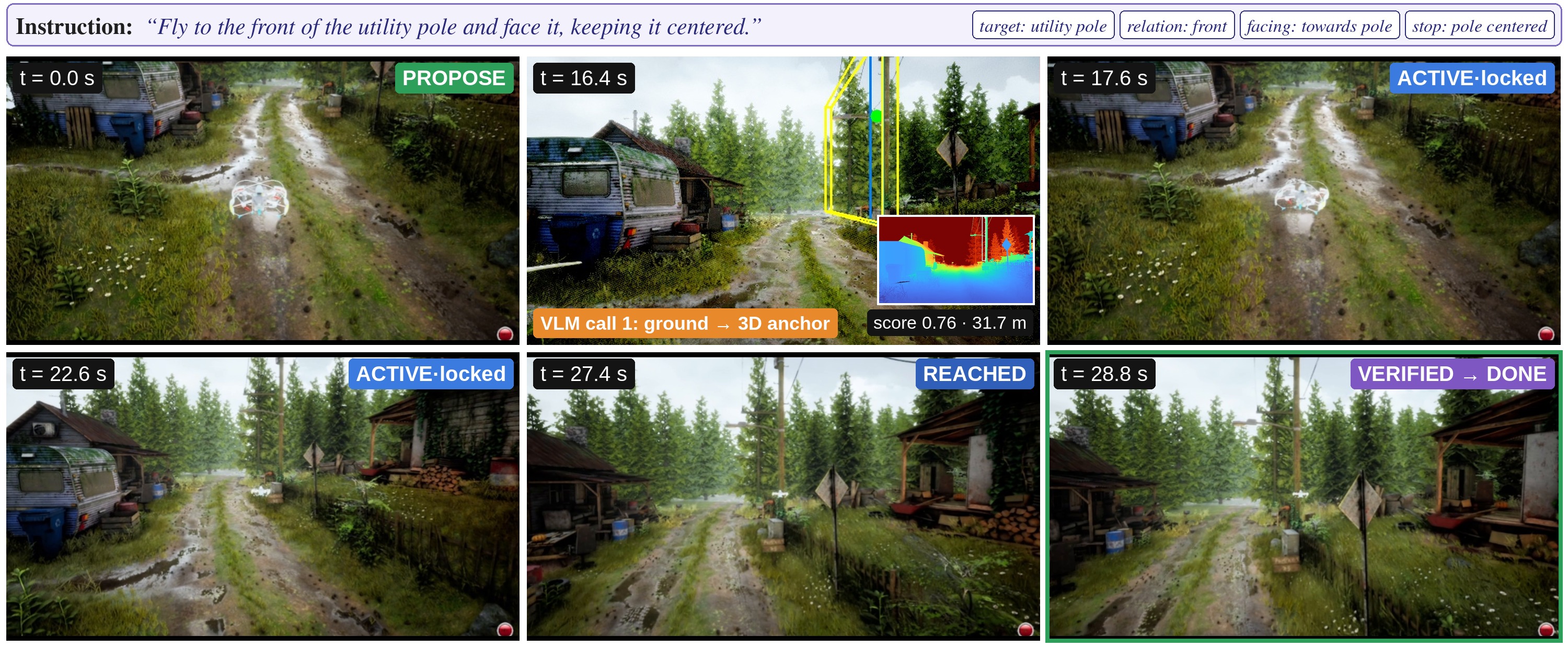}
  \caption{\textbf{REL episode in Rural Cabin}. The VLM grounds the utility pole 31.7\,m away with a score of 0.76. The UAV follows the dirt road to the front of the pole and stops facing it, with the pole centered in view.}
  \label{supp:fig:ep2}
  \vspace{4pt}
  \includegraphics[width=0.78\textwidth]{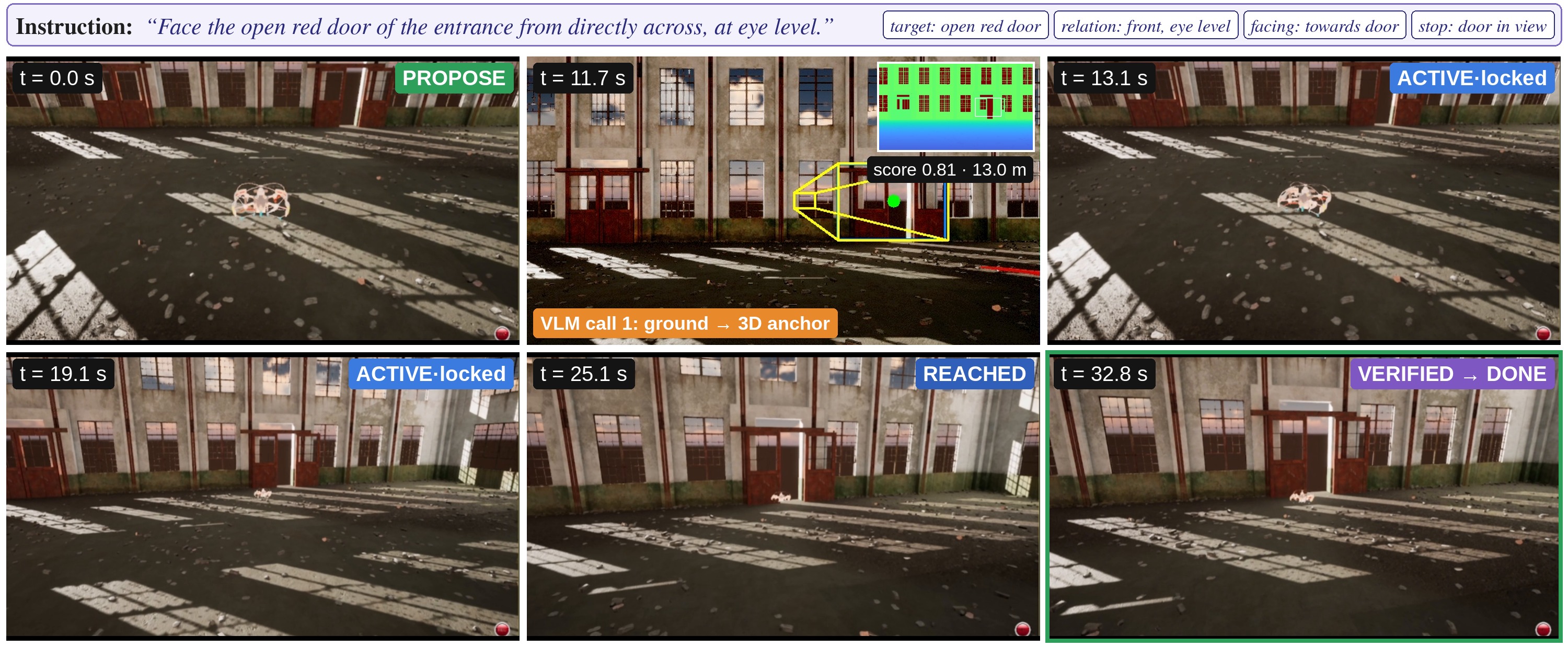}
  \caption{\textbf{OBS episode in Power Plant}. The target is a part of a building. The UAV stops directly across from the open red door at eye level and holds the view during verification.}
  \label{supp:fig:ep3}
\end{figure*}

\begin{figure*}[t]
  \centering
  \includegraphics[width=0.78\textwidth]{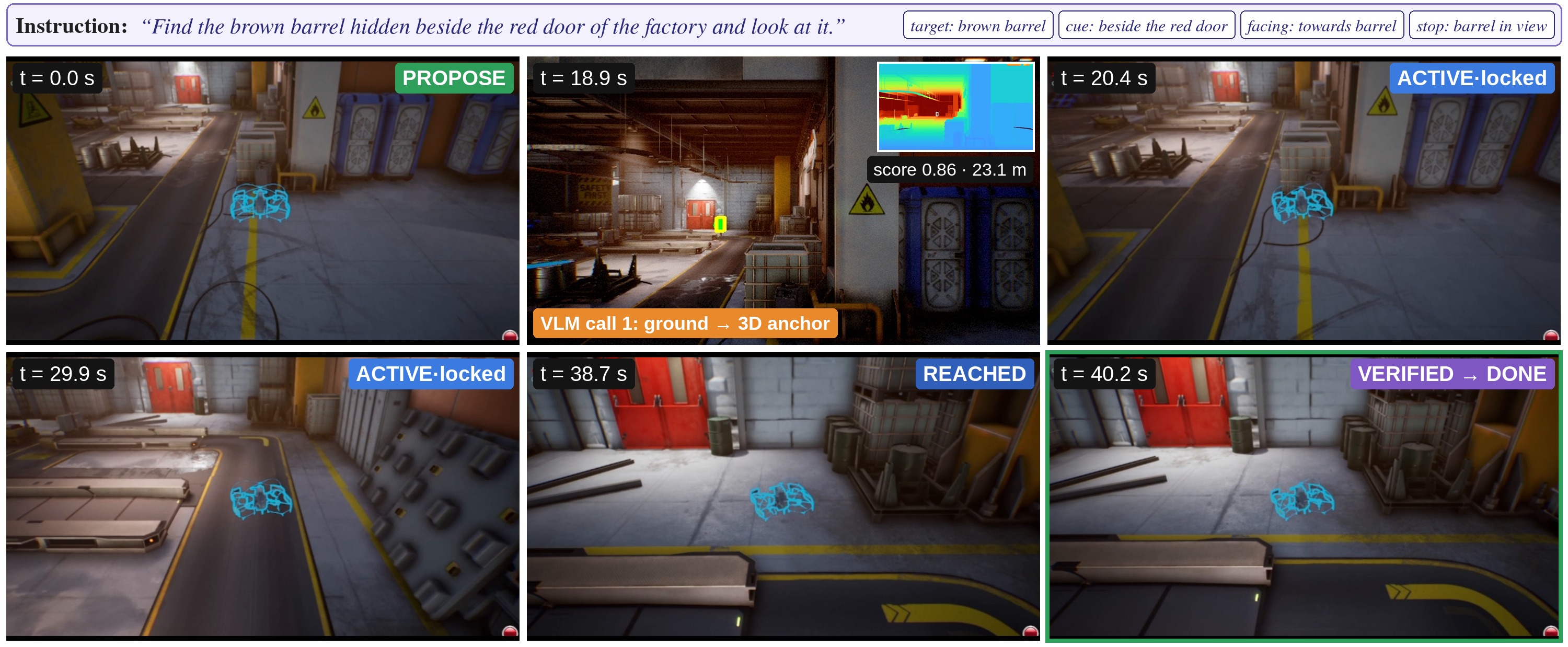}
  \caption{\textbf{SRH episode in Factory}. The barrel next to the red door is small and partly hidden behind crates. The UAV flies along the aisle until the barrel is in clear view.}
  \label{supp:fig:ep4}
  \vspace{4pt}
  \includegraphics[width=0.78\textwidth]{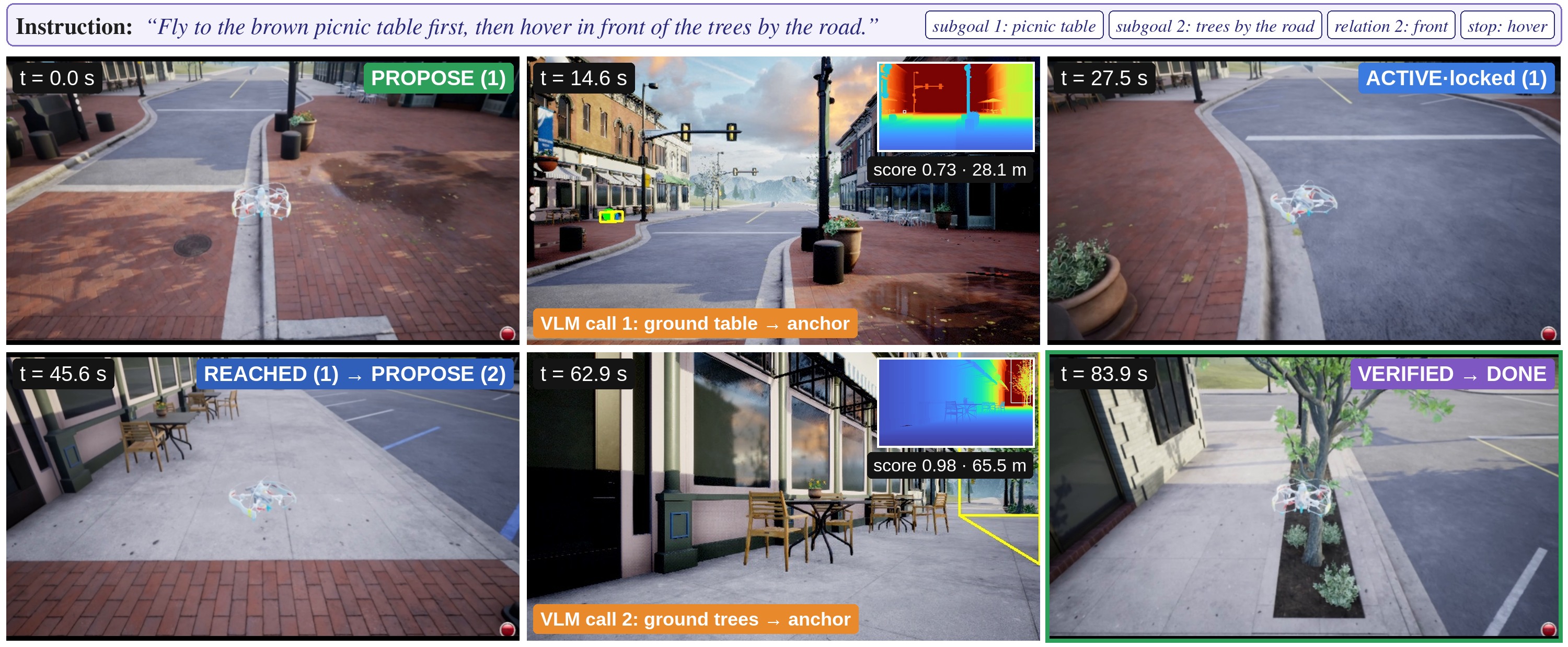}
  \caption{\textbf{MUL episode in Downtown West}. The first subgoal (picnic table) is verified at $t=45.6$\,s. The UAV then hovers while the VLM grounds the second subgoal (trees by the road) and flies to it.}
  \label{supp:fig:ep5}
\end{figure*}

\begin{figure*}[p]
  \centering
  \includegraphics[width=0.87\textwidth]{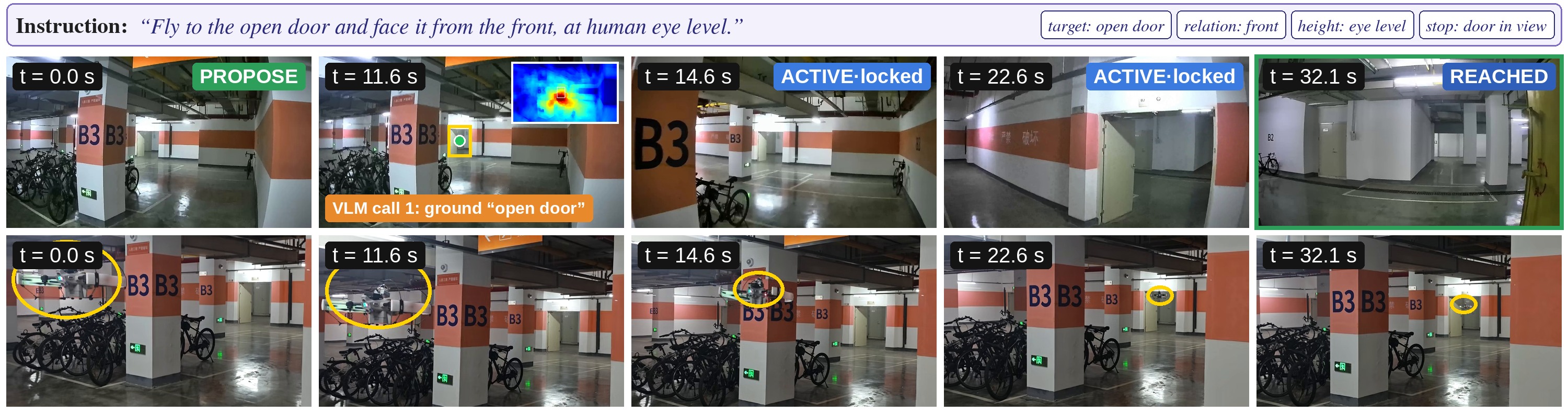}
  \caption{\textbf{Real-world OBS flight: open door at eye level.} The VLM grounds the open door behind the pillar from the start position. The UAV passes the pillar and stops in front of the doorway at the height of a human eye.}
  \label{supp:fig:real1}
  \vspace{4pt}
  \includegraphics[width=0.87\textwidth]{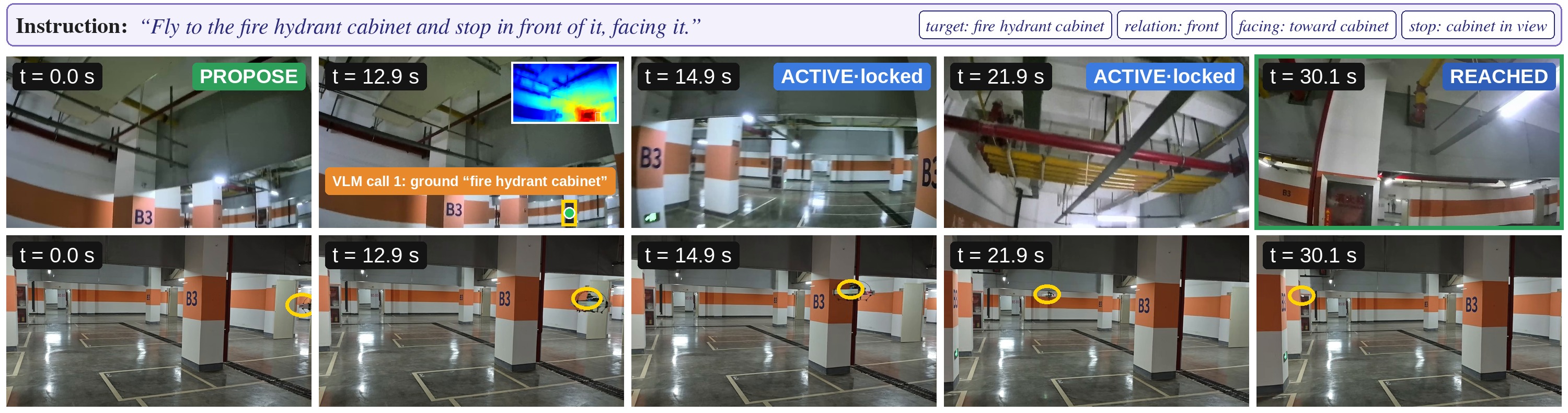}
  \caption{\textbf{Real-world REL flight: fire hydrant cabinet.} The cabinet is small and far away at the start. The UAV crosses the parking level and stops in front of the cabinet, facing it.}
  \label{supp:fig:real2}
  \vspace{4pt}
  \includegraphics[width=0.87\textwidth]{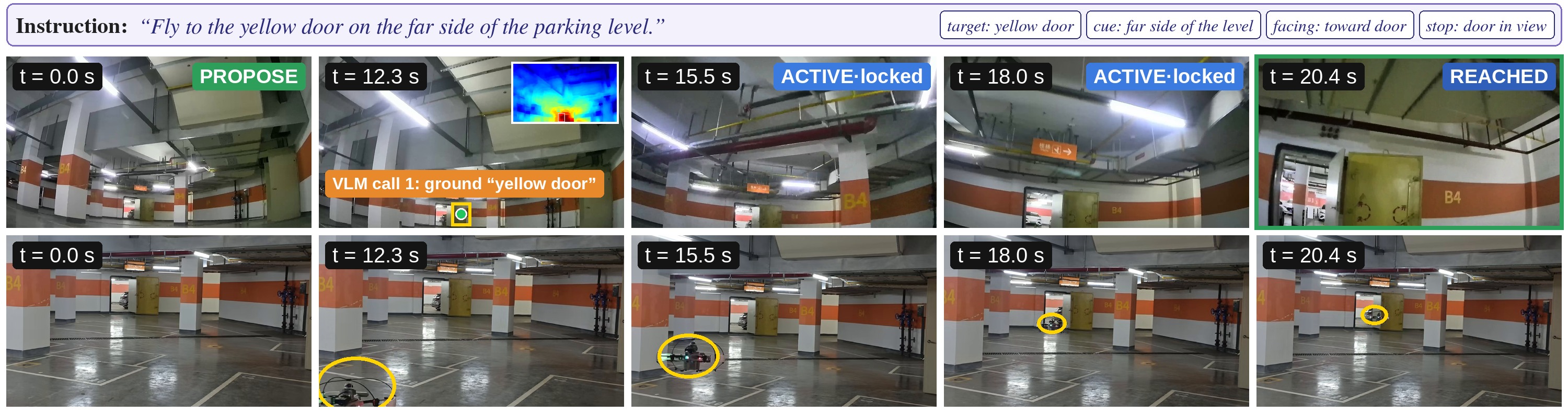}
  \caption{\textbf{Real-world OBJ flight: yellow door.} The yellow door is grounded on the far side of the parking level, and the UAV flies to it along the aisle. During the VLM call, the UAV hovers outside the third-person view.}
  \label{supp:fig:real3}
  \vspace{4pt}
  \includegraphics[width=0.87\textwidth]{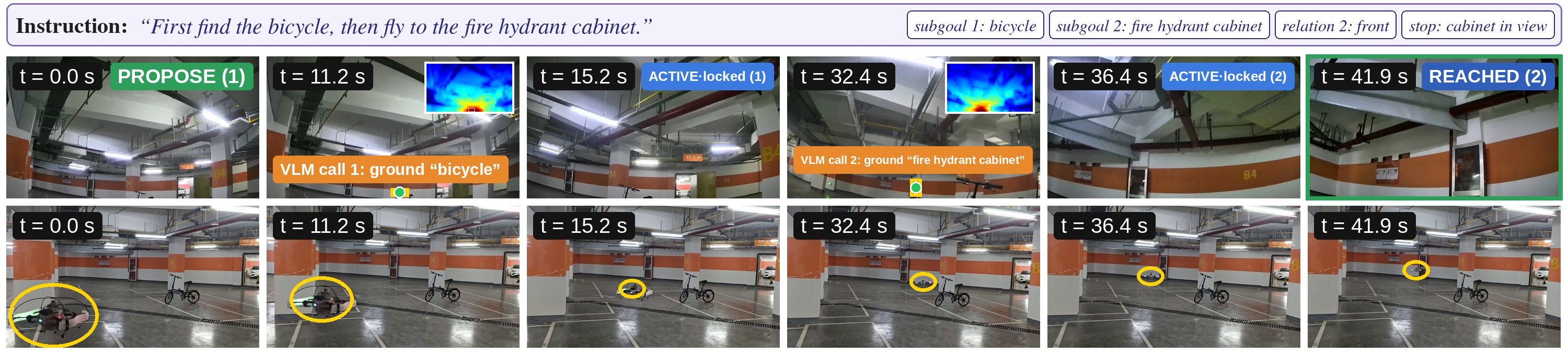}
  \caption{\textbf{Real-world MUL flight: bicycle, then fire hydrant cabinet.} The first subgoal (bicycle) is reached at $t=19.7$\,s. The UAV then hovers while the VLM verifies it and grounds the second subgoal, and flies to the cabinet.}
  \label{supp:fig:real4}
\end{figure*}

\begin{figure*}[t]
  \centering
  \includegraphics[width=0.70\textwidth]{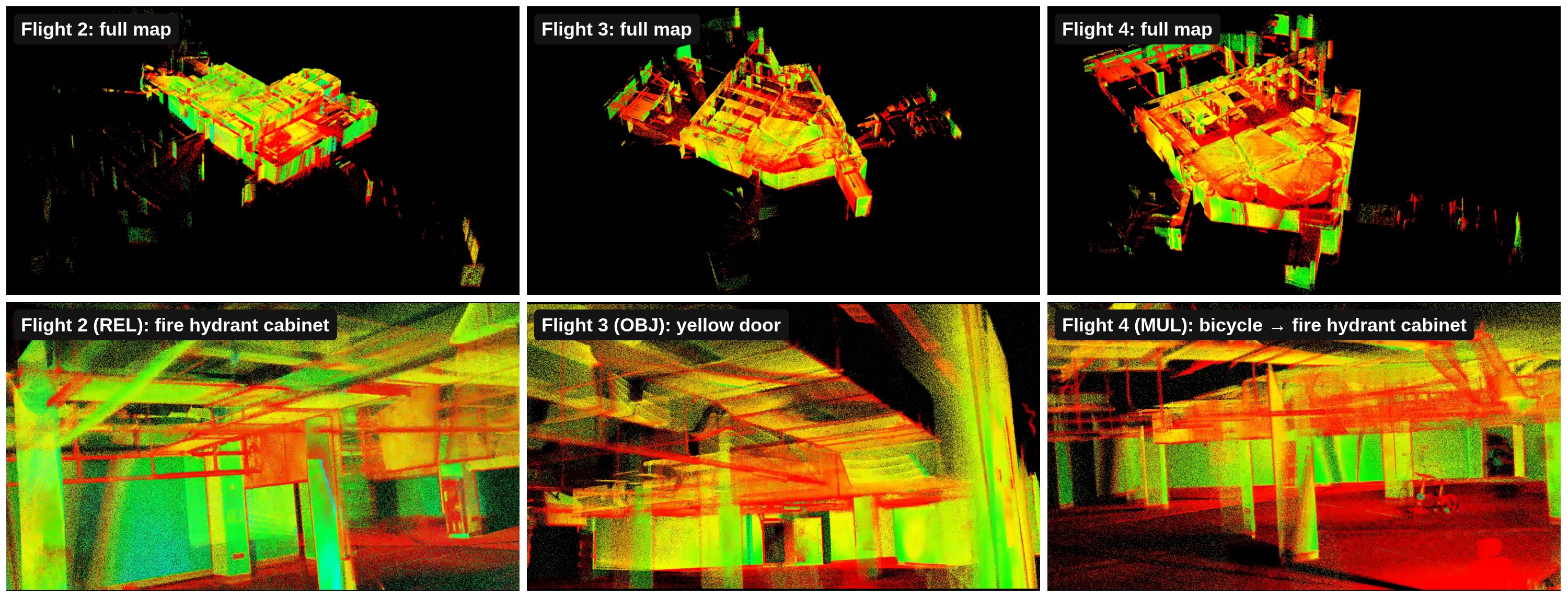}
  \caption{\textbf{Point-cloud maps of the test site}, an underground parking garage. Top: full maps; bottom: close-up views.}
  \label{supp:fig:pcd}
\end{figure*}

\paragraph{Search and VLM backbones.}
\Cref{supp:tab:abl_event} compares VLM call strategies inside \ours: calling at every step or at a fixed rate costs more calls without improving VSR, while a single call without lock updates loses the target.
\Cref{supp:tab:search} shows that the VLM cue shortens the search path, and that higher candidates help to find hidden targets.
\Cref{supp:tab:abl_vlm} varies the VLM. \ours is stable across backbones, because geometry decides the exact viewpoint, so a small VLM is sufficient.

\begin{table}[t]
\centering
\caption{\textbf{Latency breakdown of \ours.} The VLM modules are timed as inference on a warm model.}
\label{supp:tab:latency}
\small
\setlength{\tabcolsep}{4pt}
\resizebox{\linewidth}{!}{%
\begin{tabular}{l l c}
\toprule
Module & Hardware & Time \\
\midrule
Instruction parsing (once) & RTX 3090 Ti & 1.6\,s \\
Target grounding (per event) & RTX 3090 Ti & 1.3\,s \\
Depth lifting + lock update & CPU & 4\,ms \\
Viewpoint generation & CPU & 18\,ms \\
PVP planner & RTX 3090 Ti & 1.8\,ms \\
Arrival verification (per event) & RTX 3090 Ti & 1.1\,s \\
\bottomrule
\end{tabular}%
}
\end{table}

\Cref{supp:tab:latency} shows that only the VLM calls take seconds, whereas all geometric modules run in milliseconds.
This is why the number of VLM calls matters (\cref{sec:calls}).
These are inference times of single modules, as in \cref{fig:analysis}d. In the closed loop, one VLM call, from the request until the UAV receives the goal, also includes two module inferences (parsing or verification, then grounding), image capture and transfer, and a retry when the JSON output cannot be parsed, so it takes 10 to 20\,s in simulation and 11 to 13\,s on the real UAV; the run time $t$ in \cref{supp:sec:qual} counts this end-to-end time.

\section{Qualitative Results and Supplementary Video}
\label{supp:sec:qual}

\paragraph{Five episodes.}
\Cref{supp:fig:ep1,supp:fig:ep2,supp:fig:ep3,supp:fig:ep4,supp:fig:ep5} show one recorded episode of \ours for each category of \bench, in five different scenes.
The complete runs of all five episodes are provided in the supplementary video.
They follow the format and the logic of \cref{fig:run}a.
The header gives the instruction and the subgoal parsed by the VLM.
The panels are third-person views labeled with the run time $t$ since the instruction and with the lifecycle state of \cref{alg:lifecycle}; the panels marked as VLM calls show the grounding on the onboard view, with the 3D box lifted from depth (yellow), the anchor (green), the depth image, the grounding score, and the depth of the anchor.
Every episode begins in \textsc{Propose}: the UAV hovers until the VLM has parsed the instruction and grounded the target.
The run time $t$ is wall-clock time and includes each VLM call, from sending the request to receiving the reply, while the UAV hovers; in these five episodes, one call takes 11.7 to 18.9\,s.
The SVG then becomes \textsc{Active}$\cdot$locked, and the UAV flies to it without any further VLM call, while the anchor is refined from depth alone.
The goal is \textsc{Reached} by the geometric check, and the episode ends after the VLM verifies the view.
The grounding scores range from 0.73 to 0.98, and the targets are grounded from 13.0\,m to 65.5\,m away, so one grounding call is enough to define a goal far ahead of the UAV.
In the MUL episode, the same cycle runs twice, once for each subgoal.

\paragraph{Real-world flights.}
\Cref{supp:fig:real1,supp:fig:real2,supp:fig:real3,supp:fig:real4} show four flights of \ours on a real UAV in an underground parking garage, whose lighting, textures, and layout differ from all \bench scenes.
The instructions cover four task categories: an open door seen from the front at eye level (OBS), a fire hydrant cabinet to be faced (REL), a yellow door (OBJ), and a bicycle followed by the fire hydrant cabinet (MUL).
The figures follow the format of \cref{supp:fig:ep1,supp:fig:ep2,supp:fig:ep3,supp:fig:ep4,supp:fig:ep5}: the header gives the instruction and the fields parsed by the VLM, the top row is the onboard camera, and the bottom row is a third-person view of the same flight, with the UAV circled.
The panel of each VLM call shows the grounded target (yellow box, green anchor) and a depth image; since the onboard recordings contain only RGB, this depth image is rendered from the RGB view for visualization.
The two views were recorded by separate cameras, so we synchronize them by matching the motion of the UAV in both, and we cut takeoff and landing.
The run time $t$ counts from the instruction and includes the VLM calls, each of which takes 11 to 13\,s on our real system while the UAV hovers.
As in simulation, the UAV hovers in \textsc{Propose} until the VLM has grounded the target, then flies to the locked SVG without any further VLM call, and stops in \textsc{Reached}.
In the MUL flight, the VLM is called a second time, at $t=19.7$\,s, to verify the bicycle and to ground the cabinet.
\Cref{supp:fig:pcd} shows point-cloud maps of the test site.

\paragraph{Supplementary video.}
The supplementary video shows the complete runs of the five episodes and of the four real-world flights.
Each episode is labeled with its scene, its instruction, and the run time $t$.
While the UAV hovers for a VLM call, in simulation and in the real world, the video plays at $\times4$, and the flight is shown in real time.
In the real-world flights, the onboard and third-person views are shown side by side.

\paragraph{Failure modes.}
Most remaining failures of \ours have three causes.
First, among repeated objects, such as identical tables or trees, the VLM may ground the wrong instance, and the lock then follows a wrong anchor that verification only partly corrects.
Second, thin or distant targets produce few valid depth points, so the anchor and its extent are noisy.
Third, symmetric objects without an intrinsic front leave the relation sector to the observer frame, which may differ from the intent of the speaker.